\documentclass[11pt,a4paper]{article}

\usepackage[margin=0.90in]{geometry}
\usepackage[T1]{fontenc}
\usepackage{lmodern}
\usepackage{mathtools}
\usepackage{amssymb,amsfonts}
\usepackage{graphicx}
\usepackage{booktabs,array,multirow}
\usepackage{threeparttable}
\usepackage[table]{xcolor}
\usepackage{microtype}
\usepackage{flafter}
\usepackage{needspace}
\usepackage[bottom]{footmisc}
\usepackage{caption}
\usepackage{titlesec}
\usepackage[numbers,sort&compress]{natbib}
\usepackage[colorlinks=true,linkcolor=nmilink,citecolor=nmilink,urlcolor=nmilink,pdftitle={Simeron Recall pairs dual-plane retrieval with encrypted and one-bit memory},pdfauthor={Konstantinos Sarantinos, Gregory Sarantinos}]{hyperref}

\definecolor{nminavy}{HTML}{1B365D}
\definecolor{nmilink}{HTML}{1E3A5F}
\definecolor{nmitint}{HTML}{EDF2F7}

\titleformat{\section}{\large\bfseries\sffamily\color{nminavy}}{}{0pt}{}
\titleformat{\subsection}{\normalsize\bfseries\sffamily\color{black}}{}{0pt}{}
\titlespacing*{\section}{0pt}{13pt plus 3pt minus 2pt}{5pt plus 1pt}
\titlespacing*{\subsection}{0pt}{9pt plus 2pt minus 1pt}{3pt plus 1pt}

\newif\ifubclap
\makeatletter
\let\orig@underbrace\underbrace
\renewcommand{\underbrace}[1]{\@ifnextchar_{\@ub@sub{#1}}{\mathord{\orig@underbrace{#1}}}}
\def\@ub@sub#1_#2{\mathord{\orig@underbrace{#1}_{\ifubclap\mathclap{#2}\else #2\fi}}}
\makeatother
\newcommand{\tighteq}{\medmuskip=3.5mu plus 1.0mu minus 1.0mu\thickmuskip=4.5mu plus 1.0mu}

\title{\bfseries\sffamily Simeron Recall pairs dual-plane retrieval\\with encrypted and one-bit memory}
\author{Konstantinos Sarantinos \qquad Gregory Sarantinos\\[4pt]
\small Simeron Technologies, Athens, Greece\\[-1pt]
\small \texttt{\{costas, gregory\}@simeron.ai}}
\date{}

\begin{document}
\maketitle

\begin{abstract}
Frozen language models cannot learn new documents after pretraining. Fine-tuning and weight editing alter model weights directly, risk overwriting earlier skills and leave traces after deletion. Standard retrieval avoids weight edits by storing readable text beside dense indexes and external rerankers. Here we separate query routing and reranking by the frozen model from document storage to measure how much accuracy comes from neural weights and how much comes from the index. Simeron Recall pairs spherical routing codes, keyed lexical indexing, parallel SIMD search and frozen-model reranking with two interchangeable backends under one index, an encrypted compressed vault and a binary weight bank. In linear weight superposition, Bussgang sign quantization lets wider binary weights outperform higher-precision weights at every fixed byte budget. Tests on question answering, official BEIR datasets, long-context needle retrieval, agent memory and million-vector scaling expose a clear storage boundary. Replacing the binary bank with the vault keeps the same accuracy in one compact file. With zero plaintext on disk, the vault outperforms SQLite, DuckDB, Qdrant Edge and LanceDB Hybrid in hybrid CPU throughput, indexing speed and storage footprint, and surpasses dense indexes on exact code recall. Dense and pure vector graph engines still scan faster in memory, generic prompts hurt opposing-argument retrieval on ArguAna, and reranking dips slightly on an earlier seven-billion-parameter model.
\end{abstract}

Deployed language models often answer questions on private documents that change over time, e.g., corporate, clinical or legal rules, even when their weights stay fixed after pretraining. Consider an assistant answering questions on Directive-2024/14 Art. 14 as each fiscal cycle updates thresholds and deletes old rules. Accurate answers after every update require four properties at once: exact code recall, fast edits, true deletion of removed rules and compact storage with no readable text on disk.

Continued fine-tuning and low-rank adapters require gradient updates on each batch of documents \cite{hu2022lora,kirkpatrick2017ewc}, risking catastrophic forgetting under repeated updates. Model editors such as ROME, MEMIT, AlphaEdit and WISE \cite{meng2022rome,meng2023memit,fang2025alphaedit,wang2024wise} modify weights directly or attach local adapters. However, long streams of edits still cause forgetting and bleed between neighboring facts \cite{gupta2024forgetting}, and certified unlearning stays hard once documents mix inside nonlinear layers \cite{bourtoule2021unlearning,guo2020certified,maini2024tofu}. Hypernetworks that map documents into adapters \cite{charakorn2026doc2lora} and trainable memory layers avoid per-batch gradients, although they still require custom training or lose exact token recall as document counts grow.

Most deployed systems use retrieval-augmented generation (RAG) over weight updates \cite{lewis2020rag,karpukhin2020dpr,robertson2009bm25,johnson2019faiss}. Standard RAG pairs dense vector indexes \cite{reimers2019sbert} with lexical indexes and external rerankers or late interaction indexes \cite{santhanam2022colbertv2}, keeping readable document text on disk beside gigabytes of dense embeddings, external reranker weights and inverted word lists. Precomputed KV caches such as TurboRAG and CacheBlend \cite{lu2024turborag,yao2025cacheblend} speed up prompt processing, at the cost of cache storage orders of magnitude larger than the document text itself.

Associative memory models, including sparse distributed memory \cite{kanerva1988sdm}, holographic reduced representations \cite{plate1995hrr}, superposition coding \cite{cheung2019psp} and modern Hopfield networks \cite{ramsauer2021hopfield}, pack orthogonal associations linearly into a shared weight matrix with no text on disk. Under classical sign quantization \cite{bussgang1952crosscorrelation}, clipping weights to one sign bit preserves the linear signal at a fixed distortion penalty. Within a fixed byte budget, 1-bit weights trade precision for representational \emph{width}, expanding prototype dimension 16 times over 16-bit weights. To test how much external memory accuracy comes from these neural weights over the surrounding routing index, we must hold that index constant.

Here we introduce Simeron Recall, a training-free memory system for frozen models. The system separates query routing from document storage through a dual-plane index built from Haar-rotated spherical codes \cite{gao2024rabitq} and keyed lexical Bloom filters \cite{bloom1970space,aumasson2013blake2}, and the frozen model reranks its own candidates directly. We compare two interchangeable backends under one routing index, i.e., a 1-bit weight bank decoded into sparse Hopfield Layer-0 embeddings and a matched Zstandard vault under AES-256-GCM encryption, evaluating both across question answering, official BEIR retrieval \cite{thakur2021beir}, million-fact scaling and embedded databases.

\section*{Results}

\subsection*{Exact token recovery under fixed byte budgets}

\begin{figure}[htbp]
  \centering
  \includegraphics[width=\textwidth]{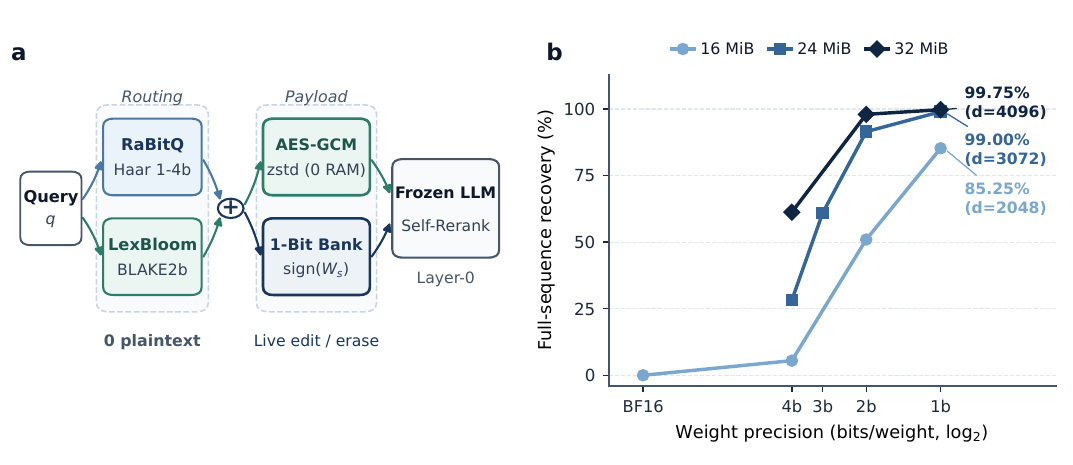}
  \caption{\textbf{Dual-plane plaintext-free architecture with pluggable payload backends and iso-budget 1-bit Bussgang optimality.} \textbf{a}, Overview of Simeron Recall. An incoming query $q$ enters two plaintext-free routing planes in parallel: Haar-rotated spherical key codes (RaBitQ, 1 to 4 bits per dimension with conformal gating) and keyed BLAKE2b lexical Bloom filters (LexBloom, 1,024 bits per document). Scale-invariant score fusion selects top-$k$ slots from either pluggable payload store, a default bucketed AES-256-GCM Zstandard vault (zero edit accumulator RAM) or a sharded 1-bit superposition weight bank $\mathrm{sign}(W_s)$ decoded into Layer-0 modern Hopfield embeddings, feeding the frozen language model for native self-reranking and generation. \textbf{b}, Full-sequence exact recovery over 500,000 stored facts on Qwen2.5-7B-Instruct ($n = 400$ evaluated sequences per point) under fixed neural weight budgets of 16, 24 and 32 MiB plotted on an inverted $\log_2$ bit-width axis from BF16 down to 1-bit.}
  \label{fig:arch_bussgang}
\end{figure}

Under a fixed byte budget, floating-point weights leave little room for prototype width $d_{\mathrm{val}}$, so interference between superposed tokens grows fast as facts enter a shard. Clipping weights to one sign bit adds a fixed Bussgang distortion \cite{bussgang1952crosscorrelation} of $2/\pi$ (about $-1.96$~dB), but 1-bit weights expand prototype width 4 times over INT4 and 16 times over BF16 inside the same storage footprint.

We tested this trade over 500,000 facts on Qwen2.5-7B-Instruct at 16, 24 and 32 MiB (Figure~\ref{fig:arch_bussgang}b and Extended Data Table~\ref{tab:ed_bussgang}). At 16 MiB, BF16 fails completely. INT4 recovers only a small fraction, while 1-bit weights already recover roughly 85\% of full sequences, and raising the budget to 24 or 32 MiB lifts 1-bit recovery above 99\%, ahead of 2-bit, 3-bit and INT4 at every budget. Extended Data Table~\ref{tab:ed_bussgang} shows why: sign clipping lowers mean readout cosine below BF16 and INT4, and the wider prototype space cuts cross-token interference enough to govern discrete token recovery.

The 2026 Directive-2024/14 Art. 14 rule (e.g., setting a 35,000 EUR threshold in Figure~\ref{fig:arch_bussgang}a) illustrates the 1-bit write path: we whiten the frozen embedding matrix in chunks via regularized ZCA and project it through random Fourier features \cite{rahimi2007rff} into unit-norm vocabulary prototypes. Each token binds into a shard matrix with a Rademacher bank key, a randomized Hadamard transform \cite{ailon2009fjlt} and position shifts via planar rotations before packing to 1 bit. Each document receives a bank key independent of its semantic routing key, keeping similar policy revisions close in retrieval space and orthogonal inside the 1-bit weights. At query time, both routing planes find candidate slots from keys alone, and retrieved slots demodulate through sparse modern Hopfield attention \cite{ramsauer2021hopfield} into Layer-0 of the frozen model.

\subsection*{Document retrieval, vault control and long-context latency}

\begin{figure}[htbp]
  \centering
  \includegraphics[width=\textwidth]{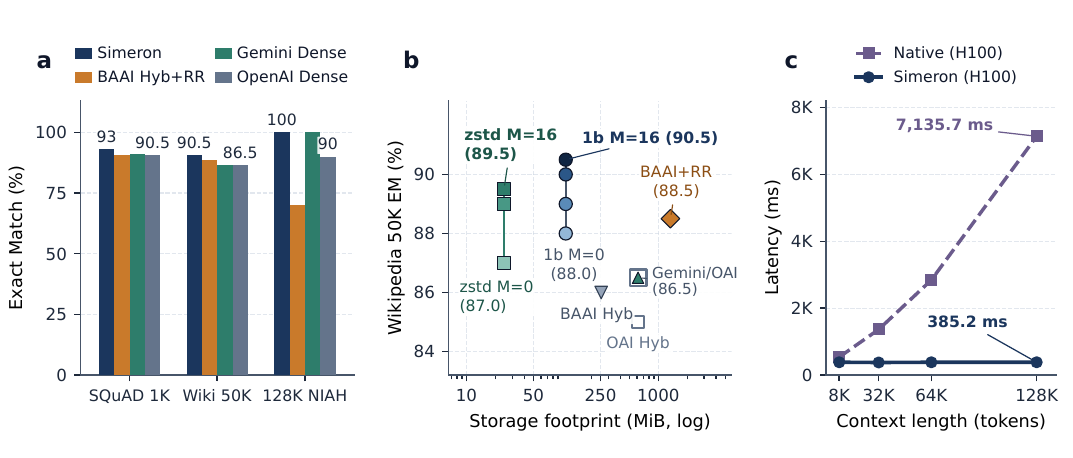}
  \caption{\textbf{Retrieval accuracy, self-reranking efficiency with encrypted vault control and matched compiled-H100 128K context latency on frozen Qwen/Qwen3.5-4B.} \textbf{a}, Accuracy on SQuAD 1K ($n = 200$), Wikipedia 50K ($n = 200$) and 128K Needle-in-a-Haystack ($n = 10$ depths) comparing Simeron Recall (pointwise self-reranking $M = 16$ on SQuAD and Wikipedia, dual-plane on NIAH) against BAAI Hybrid with bge-reranker-v2-m3 (Hybrid RRF on NIAH), Google gemini-embedding-001 Dense and OpenAI text-embedding-3-large Dense. \textbf{b}, Wikipedia 50K storage footprint (log MiB, including external reranker weights where used, and dense vectors plus raw text for commercial models) versus Exact Match, showing both pointwise self-reranking ramps: the authenticated AES-256-GCM Zstandard control at a constant 24.62 MiB ($M \in \{0, 10, 16\}$) and the 1-bit superposition bank at 108.42 MiB ($M \in \{0, 8, 10, 16\}$). \textbf{c}, Matched compiled-H100 Needle-in-a-Haystack median latency from 8K to 128K tokens ($n = 5$ depths per length, identical H100 GPU with compiled causal-convolution and linear-attention kernels and PyTorch SDPA for both systems).}
  \label{fig:frontier_rag}
\end{figure}

We evaluated Simeron Recall on frozen Qwen/Qwen3.5-4B \cite{qwen3techreport} against commercial dense embedders and an external cross-encoder on SQuAD 1K \cite{rajpurkar2016squad}, Wikipedia 50K, one million facts and 128K Needle-in-a-Haystack (NIAH) \cite{hsieh2024ruler} (Figure~\ref{fig:frontier_rag}a and Extended Data Table~\ref{tab:master_qwen35}). All 50,000 Wikipedia documents pack in under a minute with nearly exact readout over seven million tokens. Even with no reranking, Simeron Dual-Plane outperforms Google gemini-embedding-001 \cite{lee2025geminiemb} and OpenAI text-embedding-3-large on Wikipedia 50K at 88.0\% Exact Match in under a fifth of their storage. To avoid external reranker weights, we feed top-$M$ candidate documents into Layer-0 so the frozen model scores relevance directly. In Figure~\ref{fig:frontier_rag}b, widening the pointwise pool from $M = 0$ to $M = 16$ raises Wikipedia accuracy vertically at fixed storage to 90.5\% ahead of BAAI Hybrid+Reranker with zero extra weights. Pointwise reranking also leads SQuAD 1K (Figure~\ref{fig:frontier_rag}a). Single-pass listwise reranking reaches the top token F1 on Wikipedia at lower latency (Extended Data Table~\ref{tab:ed_industry}).

We next swapped only the storage backend inside the same index and reranker to test how much accuracy \emph{actually} needs 1-bit weights. Since packed 1-bit weights dominate Wikipedia storage, replacing them with the AES-256-GCM Zstandard vault cuts Wikipedia storage over four times at 1-bit routing (Figure~\ref{fig:frontier_rag}b). The vault packs in under one second with lossless decoding and zero plaintext leaks. Pointwise accuracy in the vault stays ahead of Google, OpenAI and BAAI Hybrid+Reranker in over ten times less storage than commercial dense indexes. Since the vault stores compressed UTF-8 text and not vocabulary-locked weights, a vault built for Qwen3.5-4B loads directly onto frozen Qwen2.5-7B-Instruct with no repacking and reaches 88.0\% SQuAD Exact Match ($n = 50$). Vault edits finish under half a millisecond with zero host accumulator RAM, compared with 3 GiB of FP32 accumulators for editable 1-bit shards.

This storage savings carries a latency tradeoff. Unbucketed listwise or pointwise reranking on an A100 GPU adds roughly a quarter to half a second per Wikipedia query (Extended Data Table~\ref{tab:ed_industry}), and prompt bucketing brings compiled H100 listwise reranking latency below 90 ms (Figure~\ref{fig:beir_sqlite}d). Results also depend on the frozen host model. On the older Qwen2.5-7B-Instruct model \cite{qwen25techreport}, Simeron Dual-Plane outperforms BM25, ColBERTv2 \cite{santhanam2022colbertv2}, Anthropic Contextual Retrieval, TurboRAG KV \cite{lu2024turborag} and GRACE \cite{hartvigsen2023grace}, and listwise reranking improves three of four BEIR datasets (Extended Data Table~\ref{tab:ed_2026_beir_sqlite}). On Wikipedia and SQuAD QA for Qwen2.5-7B-Instruct, however, native reranking dips slightly below Dual-Plane alone (Extended Data Table~\ref{tab:ed_industry}). Instruction calibration in the frozen model likely governs native reranking more than model size alone.

Figure~\ref{fig:frontier_rag}c isolates prompt-length latency on 128K NIAH using one compiled H100 GPU with compiled causal convolution and linear attention kernels \cite{yang2025gateddeltanet} and PyTorch scaled dot-product attention. Simeron holds flat near 385 ms median from 8K to 128K tokens, since answer generation dominates latency and index scan plus decryption takes only a few milliseconds. Compiled native Qwen3.5-4B scales linearly past seven seconds at 128K, over 18 times slower than Simeron (and slower still in uncompiled PyTorch fallback). Native inference keeps 100\% accuracy across all five depths in the Figure~\ref{fig:frontier_rag}c latency sweep. Simeron matches 100\% through 64K and on the separate ten-depth chunked 128K benchmark in Figure~\ref{fig:frontier_rag}a, dipping to four of five depths under raw sliding windows. On an expanded ten-depth compiled-H100 parity suite at 128K, native Qwen3.5-4B, sentence chunking with 4-bit RaBitQ and fixed windows all tie at 90.0\% accuracy (Extended Data Table~\ref{tab:ed_2026_beir_sqlite}).

\subsection*{Million-fact scaling, streaming updates and algebraic erasure}

\begin{figure}[htbp]
  \centering
  \includegraphics[width=\textwidth]{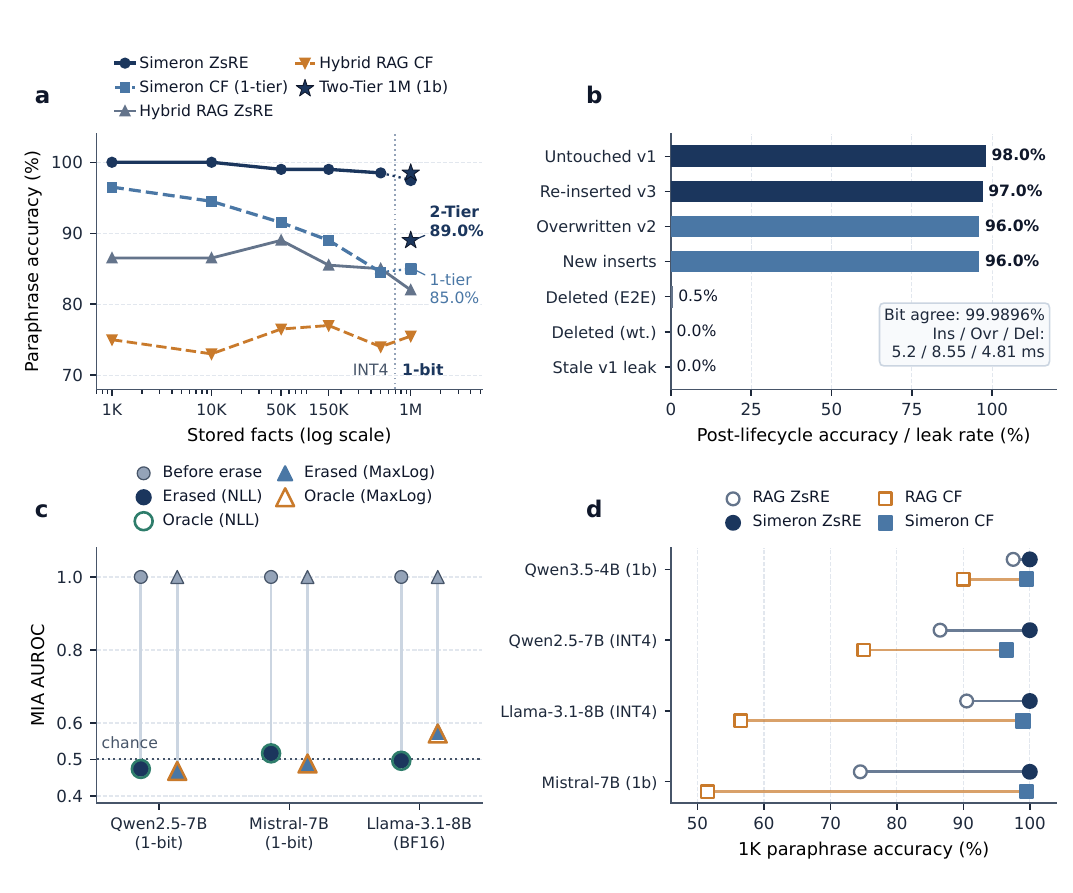}
  \caption{\textbf{Million-fact scaling, ten-thousand-operation continual lifecycle, oracle-matched unlearning and cross-backbone transfer.} \textbf{a}, Paraphrase accuracy from 1,000 to 1,000,000 stored facts on Qwen2.5-7B-Instruct ($n = 200$ queries per split) comparing single-tier Simeron against FP32 Hybrid RAG. The 1K to 500K scaling sweep used INT4 bank weights (500K 1-bit matches within 0.5 points at 98.0\% ZsRE and 84.0\% CounterFact), whereas 1M Compact (97.5\% ZsRE, 85.0\% CounterFact) and Two-Tier stars (98.5\% ZsRE, 89.0\% CounterFact) use packed 1-bit weights across the dotted precision boundary. \textbf{b}, Accuracy and leakage rates after 10,000 mixed live streaming inserts, overwrites, deletions and re-insertions over 50,000 facts, achieving 99.9896\% bit agreement with a freshly built oracle. \textbf{c}, First-token membership inference attack (MIA) AUROC using negative log-likelihood (NLL) and maximum logit before erasure, after algebraic erasure and for an exact retrain oracle on Qwen2.5-7B (1-bit), Mistral-7B (1-bit) and Llama-3.1-8B (BF16), relative to the 0.50 chance line. \textbf{d}, Training-free drop-in transfer on four frozen model families at 1,000 facts (1-bit on Qwen3.5-4B and Mistral-7B, INT4 on Qwen2.5-7B and Llama-3.1-8B) versus FP32 Hybrid RAG.}
  \label{fig:scale_lifecycle}
\end{figure}

At one million facts, false triggers on unseen queries and key crowding test compact 1-bit routing. We built a unified fact store from ZsRE \cite{levy2017zsre}, CounterFact \cite{meng2022rome}, TriviaQA \cite{joshi2017triviaqa} and Wikidata/T-REx distractors \cite{vrandecic2014wikidata,elsahar2018trex} with unsupervised spherical midpoint gating. Figure~\ref{fig:scale_lifecycle}a tracks paraphrase accuracy from 1K to 1M facts on Qwen2.5-7B-Instruct using INT4 weights up to 500K and 1-bit weights at 1M (where 500K 1-bit weights stay within half a point of INT4). ZsRE stays above 97.5\% over three orders of magnitude. CounterFact tapers as denser distractors crowd borderline paraphrases in code space. Single-tier Simeron Compact still surpasses FP32 Hybrid RAG at one million facts on ZsRE ($p = 3.7 \times 10^{-8}$) and CounterFact ($p = 0.023$). Two-Tier routing recovers most of the drop.

Extended Data Table~\ref{tab:master_qwen35} shows the same CounterFact behavior on Qwen3.5-4B. Compact routing yields the lowest TriviaQA false trigger rate, although it trails FP32 Dense RAG on CounterFact when rephrased queries miss the top-1 threshold. A three-candidate Layer-0 Two-Tier pass over borderline queries lifts CounterFact to 89.5\% in roughly 317 MiB. Under the vault at one million facts, Two-Tier accuracy matches the 1-bit bank in under half the storage with sub-millisecond edits, zero edit accumulator RAM and zero Kullback-Leibler (KL) divergence drift after erasure. In paired 1M QA tests on Qwen3.5-4B ($n = 600$, Extended Data Table~\ref{tab:ed_2026_beir_sqlite}), encrypted Two-Tier outperforms unencrypted SQLite Top-3 on ZsRE ($p = 0.039$), improves unseen TriviaQA abstention by over five points and ties on CounterFact ($p = 1.0$). In a separate Qwen2.5-7B ablation, adding a lexical Bloom plane cut TriviaQA false triggers and lowered CounterFact to 81.0\% ($p = 0.057$). Lexical hashing aids exact codes far more than paraphrased facts that share few surface words.

A linear FP32 accumulator converts live inserts, overwrites and deletions into outer-product updates before repacking. We ran 10,000 mixed edits over 50,000 facts and compared repacked 1-bit weights against a fresh oracle (Figure~\ref{fig:scale_lifecycle}b). Repacked weights agreed with the fresh oracle on 99.9896\% of bits, with the tiny residual coming from floating-point rounding near zero. Overwritten and unmodified facts kept full accuracy with zero stale leakage. Weight probes of deleted facts fell to zero at a few milliseconds per edit.

White-box membership inference audits \cite{liu2025unlearning} over 50 scattered deletions on 1-bit Qwen2.5-7B, 1-bit Mistral-7B \cite{jiang2023mistral} and BF16 Llama-3.1-8B \cite{dubey2024llama3} confirm the same erasure behavior (Figure~\ref{fig:scale_lifecycle}c and Extended Data Table~\ref{tab:ed_unlearning}). Prior to erasure, first-token negative log-likelihood and max-logit attackers separate stored from unseen facts completely. After millisecond erasure, attacker AUROC falls onto the retrain oracle on all three models. Even where finite-sample base logits on Llama-3.1-8B drift slightly above 0.50, erased scores match the retrain oracle, confirming that the drift reflects the frozen base model prior and not leftover memory. Retained and sibling accuracy stay at 99 to 100\%, and full SQuAD document erasure cuts deleted weight recall to zero and leaves retained documents intact.

At 1,000 facts, Figure~\ref{fig:scale_lifecycle}d tests drop-in transfer on four frozen model families with 1-bit weights on Qwen3.5-4B and Mistral-7B and INT4 on Qwen2.5-7B and Llama-3.1-8B (1-bit ZsRE also verified on Qwen2.5-7B). Simeron keeps high paraphrase accuracy on all four models (three-seed CounterFact s.d. of 1.15 points on Qwen2.5-7B-Instruct), exceeding FP32 Hybrid RAG by up to 48 points on Mistral-7B and Llama-3.1-8B CounterFact, and two-hop retrieval transfers to HotpotQA \cite{yang2018hotpotqa} and 2WikiMultihopQA \cite{ho2020twowiki} (Extended Data Table~\ref{tab:ed_industry}). Triton kernels \cite{tillet2019triton} on A100 GPUs run batch-32 queries over one million facts in single-digit milliseconds, block decoding speeds vocabulary projection over seven times with identical outputs, and live overwrites demodulate prior tokens straight from the FP32 accumulator with no stored old text (Extended Data Table~\ref{tab:ed_2026_beir_sqlite}).

\subsection*{Open embedders, six-dataset BEIR and matched SQLite controls}

\begin{figure}[htbp]
  \centering
  \includegraphics[width=\textwidth]{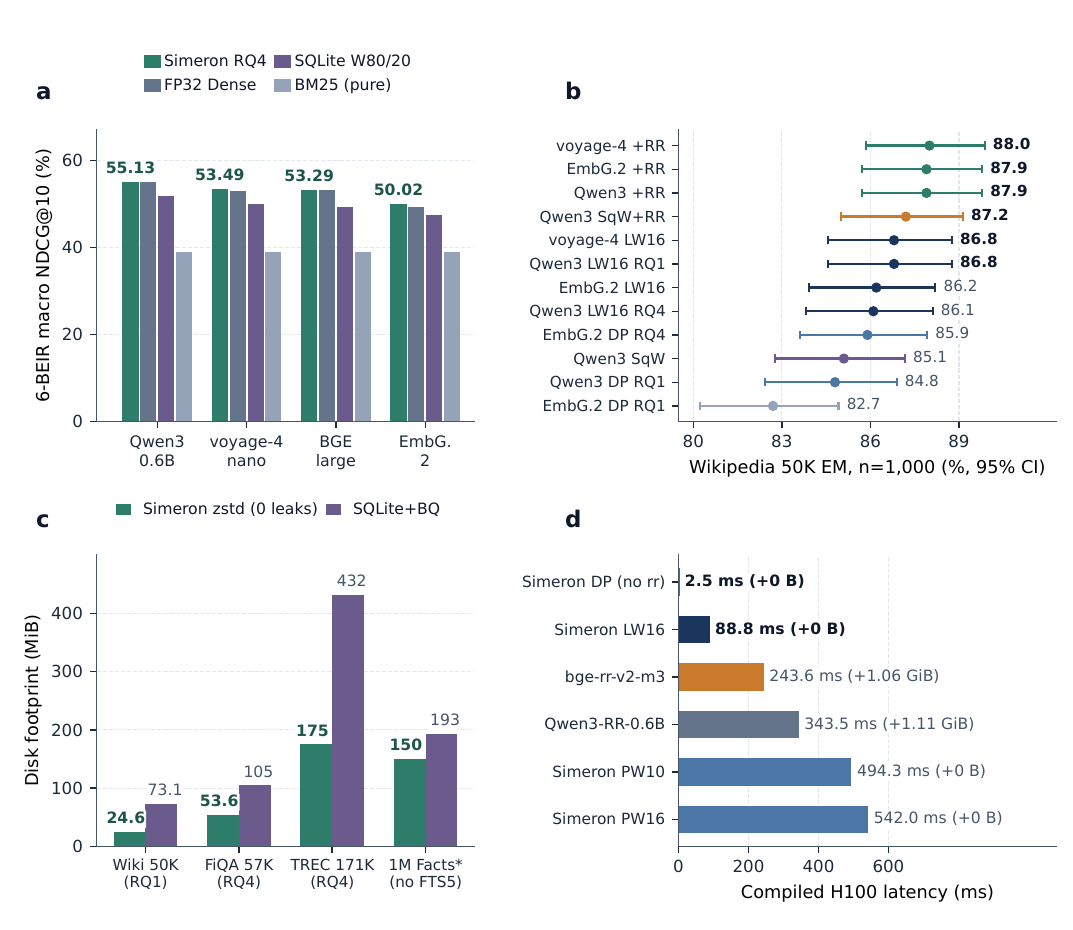}
  \caption{\textbf{Six-dataset official BEIR retrieval, expanded Wikipedia QA across three open embedders, matched SQLite storage and compiled H100 reranker latency.} \textbf{a}, Six-dataset official BEIR macro NDCG@10 (SciFact, NFCorpus, FiQA, TREC-COVID, ArguAna and SciDocs, totaling 3,727 queries over 272,117 documents) across Qwen3-Embedding-0.6B, voyage-4-nano, BAAI/bge-large-en-v1.5 and Google EmbeddingGemma 2, comparing Simeron zstd-AEAD (4-bit RaBitQ, zero leaks) against uncompressed FP32 Dense, weighted SQLite FTS5 with binary FAISS and Zstandard (80/20 RRF) and pure standalone BM25. \textbf{b}, Expanded Wikipedia 50K Exact Match ($n = 1{,}000$ queries, Wilson 95\% confidence intervals) on frozen Qwen/Qwen3.5-4B comparing 1-bit and 4-bit RaBitQ across three open embedders against weighted SQLite. \textbf{c}, Disk footprint comparison against matched SQLite with binary FAISS and Zstandard across Wikipedia 50K (1-bit RaBitQ), FiQA 57.6K (4-bit), TREC-COVID 171K (4-bit) and one million facts (non-FTS5 SQLite control). \textbf{d}, Compiled H100 latency for retrieval-only Simeron Dual-Plane (2.5 ms), prompt-bucketed listwise self-reranking (88.8 ms median, $M = 16$), external cross-encoders ($M = 16$) and pointwise self-reranking ($M \in \{10, 16\}$) beside added model weight budgets.}
  \label{fig:beir_sqlite}
\end{figure}

We evaluated retrieval transfer on four open embedders over six official BEIR datasets \cite{thakur2021beir} totaling 3,727 queries against standalone BM25, uncompressed FP32 dense search and weighted SQLite FTS5 controls (Figure~\ref{fig:beir_sqlite}a and Extended Data Table~\ref{tab:ed_2026_beir_sqlite}). Simeron 4-bit RaBitQ outperforms standalone BM25 on every dataset and improves substantially on weighted SQLite in pooled permutation tests for all four embedders ($p = 0.0002$ each, e.g., gaining over three macro NDCG@10 points on Qwen3-Embedding-0.6B). Without LexBloom, retrieval degrades on every embedder. Full Simeron slightly exceeds uncompressed FP32 dense search on macro NDCG@10 for all four embedders. Matched 1-bit Simeron also surpasses weighted SQLite on all three 1,024-dimensional embedders. On Qwen3-Embedding-0.6B, listwise reranking with no external weights improves on weighted SQLite ($p = 0.0002$) and lifts the five factual and topical datasets above gigabyte Qwen3-Reranker-0.6B on pooled micro-average ($p = 0.028$), with leads on both FiQA and SciDocs. ArguAna is the clear exception: listwise NDCG@10 drops nearly seven points below Dual-Plane and trails Qwen3-Reranker by almost ten points (Extended Data Table~\ref{tab:ed_2026_beir_sqlite}). We hypothesize that our generic support prompt clashes with opposing-argument retrieval in ArguAna, and task-specific prompting is left for future evaluation.

We next extended Wikipedia QA to 1,000 queries on three open embedders to check end-to-end generation (Extended Data Table~\ref{tab:ed_2026_beir_sqlite}). In Figure~\ref{fig:beir_sqlite}b,c, 1-bit routing on Qwen3-Embedding-0.6B matches weighted SQLite in a third of the storage with zero plaintext leaks. Listwise reranking reaches 86.8\% Exact Match on both Qwen3-Embedding-0.6B (1-bit) and voyage-4-nano (4-bit, with 86.1\% on 4-bit Qwen3-Embedding-0.6B and 86.2\% on EmbeddingGemma 2) in a small fraction of the storage needed for SQLite with Qwen3-Reranker. On shorter 768-dimensional EmbeddingGemma 2, fewer sign bits per vector leave a gap that switching from 1-bit to 4-bit routing closes by over three points. Listwise reranking on voyage-4-nano surpasses Dual-Plane ($p = 0.0079$) and ties Qwen3-Reranker statistically ($p = 0.081$). Qwen3-Embedding-0.6B listwise reranking matches weighted SQLite with Qwen3-Reranker ($p = 0.152$).

Figure~\ref{fig:beir_sqlite}c compares vault storage against matched SQLite FTS5 controls. Storage drops two to three times below SQLite FTS5 on Wikipedia, FiQA and TREC-COVID with zero exposed text. At one million facts, the vault stays 22\% smaller than unencrypted non-FTS5 SQLite. On CPUs, transposed 64-bit LexBloom paired with two-stage 4-bit RaBitQ preserves exact GPU ranking on FiQA and accelerates server scans (Extended Data Table~\ref{tab:ed_2026_beir_sqlite}). On AMD EPYC, Simeron scans and decrypts FiQA in roughly 3 ms at 1-bit and 5 ms at 4-bit, outpacing filtered SQLite, FAISS SQ4 and encrypted SQLCipher on FiQA and Wikipedia.

On Intel Xeon, 1-bit RaBitQ outpaces SQLite and SQLCipher on FiQA, Wikipedia and TREC-COVID, and 4-bit runs twice as fast on TREC-COVID, whereas 4-bit trails SQLite on FiQA and Wikipedia (Extended Data Table~\ref{tab:ed_2026_beir_sqlite}). Approximate FP32 FAISS HNSW and lexical BM25S scan faster on CPU. However, HNSW requires nearly five times more storage and BM25S exposes most probed vocabulary terms. GPU scans finish under 3 ms up to 171K documents. On an Apple M4 Max laptop, the Wikipedia vault loads in 30 ms and runs all four CPU and MPS modes in roughly 2 to 3 ms using about 7 MiB of scan heap, sensitivity sweeps on SciFact, NFCorpus and FiQA stay flat over lexical weights and Bloom sizes, and setting bucket size $B = 1$ matches unencrypted SQLite write speed over the compact $B = 32$ default.

Unbucketed listwise reranking triggers repeated Triton linear-attention recompilations on compiled GPUs as prompt lengths vary. Discrete prompt length buckets remove those recompilations and cut compiled H100 listwise latency from over 400 ms down to under 90 ms median with identical top-1 selections and zero added weights (Figure~\ref{fig:beir_sqlite}d). In Figure~\ref{fig:beir_sqlite}d, bucketed listwise reranking runs nearly three times faster than bge-reranker-v2-m3 and almost four times faster than Qwen3-Reranker-0.6B. Security audits reject all seven AES-256-GCM and full-file tamper attacks with zero plaintext leaks and zero LexBloom false positives over 128,000 unseen probes, and four-bit RaBitQ preserves pairwise cosine correlation at $r = 0.9917$, quantifying the offline geometry signal removed by full-file encryption.

\subsection*{Parallel SIMD search, fast indexing, encrypted WAL and 2026 embedded databases}

\begin{figure}[htbp]
  \centering
  \includegraphics[width=\textwidth]{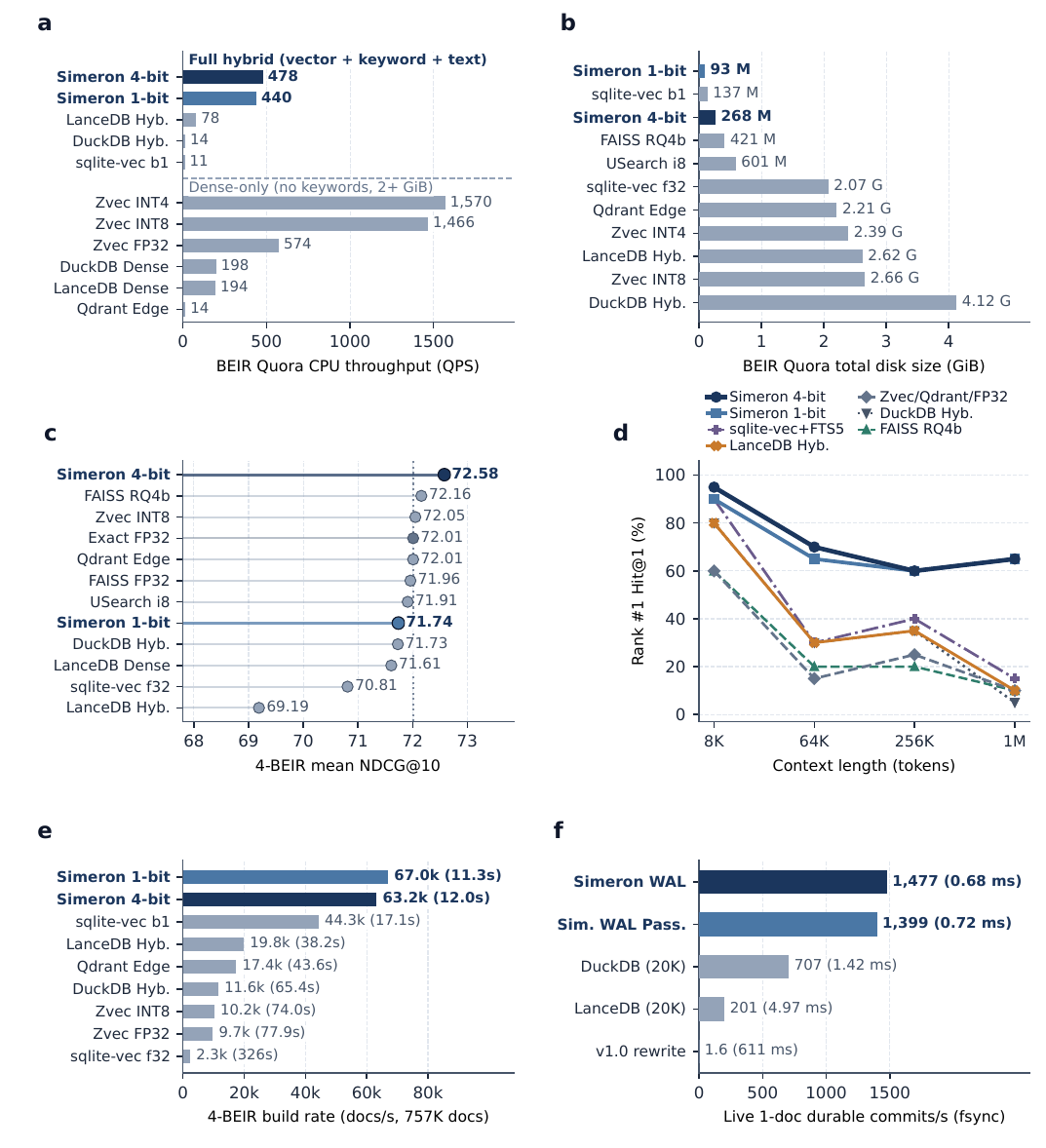}
  \caption{\textbf{Same-CPU comparison against 2026 embedded vector databases, 1M-token needle retrieval, bulk indexing and live single-document encrypted WAL commits on AMD EPYC AVX-512.} \textbf{a}, Single-query CPU throughput ($B = 1$, median QPS, linear scale) on BEIR Quora (522.9K documents, Qwen3-Embedding-0.6B), separating full hybrid databases (vector plus keyword search and text, with Simeron Recall v1.1.0 at 8 threads and AES-256-GCM decryption) from dense-only vector engines (Zvec, DuckDB Dense, LanceDB Dense and Qdrant Edge). \textbf{b}, Total disk footprint on BEIR Quora (linear GiB, including Zstandard text for vector-only FAISS and USearch libraries). \textbf{c}, Four-corpus mean NDCG@10 across SciFact, FiQA, TREC-COVID and Quora 522.9K relative to Exact FP32 cosine search. \textbf{d}, Rank \#1 retrieval accuracy from 8K to 1M tokens (10 exact-ID and 10 semantic needles per length). \textbf{e}, Total bulk index build rate and wall-clock time across all four BEIR datasets (757,084 documents from precomputed embeddings). \textbf{f}, Live single-document durable commit throughput and latency (\texttt{fsync=True}) appending one new document to the 268 MiB BEIR Quora vault via the encrypted WAL versus unencrypted DuckDB and LanceDB inserts at 20,000 rows and a v1.0 full-file rewrite.}
  \label{fig:sota2026_mt}
\end{figure}

Single-threaded linear scans and Python-side tokenization slow down both search and indexing once a corpus passes a hundred thousand documents, and rewriting a whole encrypted archive on every single-document insert creates a steep write penalty. To eliminate all three bottlenecks in v1.1.0, we paired orthogonal residual spherical quantization (IVF-ExRaBitQ with 32-vector FastScan tables), keyed block-max BM25 postings with optional Bloom filters and query-side semantic gating with multi-threaded C99 build kernels and a single-file hash-chained encrypted write-ahead log (WAL) inside a persistent C99 SIMD worker pool over AVX-512, AVX2 and ARM64 NEON, defaulting to eight threads. We tested the vault against 2026 embedded databases on the same AMD EPYC AVX-512 server CPU (Figure~\ref{fig:sota2026_mt} and Extended Data Table~\ref{tab:ed_sota2026_mt}). On 522.9K real Quora documents, 4-bit Simeron leads all full hybrid embedded databases at 2.09 ms median (1.97 ms with whole-file passphrase encryption) in 268 MiB, running six times faster than LanceDB Hybrid, 35 to 44 times faster than DuckDB Hybrid, Qdrant Edge and binary sqlite-vec, and over 700 times faster than float32 sqlite-vec (Figure~\ref{fig:sota2026_mt}a). One-bit routing shrinks the full encrypted vault and document text to 93 MiB, the smallest footprint among all tested embedded databases and vector libraries, at 2.27 ms median (Figure~\ref{fig:sota2026_mt}b). Two faster non-hybrid cases stand out on the same CPU: unencrypted dense HNSW indexes in Zvec scan faster in over two gigabytes with all 20 plaintext probes exposed and no keyword plane (and Zvec INT4 drops sharply on Cohere-1M recall), and vector-only HNSW libraries without document storage or encryption scan in fractions of a millisecond in memory.

Over SciFact, FiQA, TREC-COVID and Quora, default 4-bit Simeron holds the top four-corpus mean NDCG@10 (72.58, with 72.55 under full-file passphrase encryption) ahead of FAISS HNSW-RaBitQ, Zvec INT8 and exact FP32 cosine search (Figure~\ref{fig:sota2026_mt}c), as keyed lexical matching catches rare scientific terms, medical names and exact question wording that dense embeddings blur. One-bit Simeron reaches 71.74 mean NDCG@10, beating DuckDB Hybrid, LanceDB and sqlite-vec in roughly a third of the storage (rising to 83.72 on Quora and 45.36 on FiQA, with mini-batch cluster variance on the 50-query TREC-COVID split). On Cohere-1M, Simeron 1-bit IVF builds and saves in 5.45 s under a hundred megabytes, and Simeron 4-bit IVF builds and saves in 6.24 s while passing 96\% Recall@10 in about 351 MiB, five to thirteen times faster to build than LanceDB, Qdrant Edge, FAISS, DuckDB and Zvec in ten times less storage (Extended Data Table~\ref{tab:ed_sota2026_mt}).

Multi-threaded C99 indexing and the encrypted WAL remove the write bottleneck across both bulk ingestion and live updates (Figure~\ref{fig:sota2026_mt}e,f and Extended Data Table~\ref{tab:ed_sota2026_mt}). Moving tokenization, stemming, keyed hashing and residual quantization into C99 cuts full encrypted hybrid indexing across all four BEIR datasets to roughly 11 to 12 seconds (with long medical abstracts on TREC-COVID building 17 times faster than Python tokenization), ahead of unencrypted sqlite-vec, LanceDB, Qdrant Edge, DuckDB and Zvec. For live single-document updates on the 268 MiB Quora vault, appending one hash-chained encrypted WAL frame with \texttt{fsync=True} finishes in 0.68 to 0.74 ms (0.72 to 0.80 ms with passphrase encryption and zero plaintext leaks), faster than unencrypted DuckDB and LanceDB single-row inserts measured at 20,000 rows, while unencrypted binary sqlite-vec with FTS5 commits in 0.26 ms. In v1.2.0, parallel multi-frame Zstandard decompression, a two-level parallel Merkle manifest MAC, overlapped orthogonal matrix construction and coalesced WAL replay cut Quora 522.9K cold-start ready time (open plus first query) from 1,184 ms to 493 ms (363 ms when reloading 40 pending WAL commits and 732 ms under full-file passphrase encryption), faster than Qdrant Edge (1,231 ms) and DuckDB Hybrid (2,719 ms), while unencrypted memory-mapped engines still open faster (30 to 37 ms Zvec, 61 ms LanceDB and 104 ms sqlite-vec). Read-concurrent background compaction (\texttt{compact\_background()}) lowers foreground stall from 379 ms synchronous compaction (611 ms in v1.1.0) to 0.64 ms submission while serving 193 concurrent hybrid queries at 2.20 ms median with zero plaintext leaks. Under isolated CPU-only processes on Quora 522.9K, Simeron adds 273 MiB (1-bit) or 466 MiB (4-bit) of index RAM compared with 681 MiB for Zvec INT8, 877 MiB for LanceDB, 4.1 GiB for Qdrant Edge, 4.9 GiB for DuckDB and 2.7 MiB for disk-scanning sqlite-vec, and on tight 1\% metadata pre-filtering (5,229 matching documents), 4-bit Simeron leads all hybrid engines at 4.03 ms and 98.54 NDCG@10 (100\% filter purity) against 14.32 ms LanceDB Hybrid, 17.85 ms sqlite-vec and 106.2 ms DuckDB Hybrid, whereas dense-only unencrypted Zvec and Qdrant Edge run in 1.34 to 1.68 ms (Extended Data Table~\ref{tab:ed_sota2026_mt}).

Long-context needle retrieval up to one million tokens exposes the sharpest gap between hybrid and dense indexes. Over mixed exact-ID and semantic needles, 4-bit and 1-bit Simeron maintain 65\% Rank \#1 accuracy while dense indexes fall to 10\% (Figure~\ref{fig:sota2026_mt}d). Extended Data Table~\ref{tab:ed_sota2026_mt} shows that exact identifier needles drive this separation: Simeron reaches 100\% where dense indexes fall to zero, and LanceDB Hybrid recovers 90\% inside the top five at 10\% Rank \#1. On LoCoMo conversational memory, encrypted Simeron 4-bit and 1-bit rank second and third ahead of sqlite-vec, DuckDB Hybrid, Zvec INT8 and Memvid v2 in under four megabytes, and v1.1.0 lifts all-category LoCoMo accuracy from 46.48 to 46.96 at half the build time. Unencrypted LanceDB Hybrid RRF holds the top score on small multi-turn chats at nearly seven times the storage. Full-file passphrase encryption preserves three-corpus BEIR accuracy and query speed with under 0.02 MiB disk overhead and no exposed text (Extended Data Table~\ref{tab:ed_sota2026_mt}).

\section*{Discussion}

In linear weight superposition, trading scalar precision for prototype width suppresses cross-slot interference at storage budgets where BF16, INT4, 2-bit and 3-bit encodings collapse. Earlier memory designs bundle storage with retrieval, either writing facts into weights via gradient updates \cite{meng2023memit,wang2024wise,charakorn2026doc2lora} or storing readable text in external indexes \cite{lewis2020rag,santhanam2022colbertv2,lu2024turborag}. By keeping routing and reranking fixed on the frozen model, our control isolates the contribution of the 1-bit bank from a compressed vault.

That matched control exposes a practical compression boundary for external memory. Whenever the 1-bit bank decodes discrete token embeddings into Layer-0 of the frozen model and does not compute \emph{inside} hidden layers, the encrypted compressed vault outperforms linear weight superposition. Under the same routing index and reranking, the vault matches accuracy on every dataset, cuts storage several-fold, removes decoding errors and host FP32 accumulators, encrypts the text and finishes edits under a millisecond with zero KL drift. Because of these practical margins, the encrypted vault serves as the default backend and the 1-bit weight bank remains an optional mode. In the routing index, keyed Bloom filters follow searchable index designs \cite{goh2003zidx} and avoid embedding inversion attacks \cite{morris2023vec2text}, and full-file encryption blocks plaintext leaks, disk inspection and bucket replay. However, hiding query frequency from an active server adversary \cite{cash2015sse} still requires oblivious RAM.

Learned memory layers such as product-key layers \cite{lample2019pkm,berges2025memory} and test-time modules such as Titans \cite{behrouz2025titans} train weights inside the backbone. Simeron Recall trains no backbone weights. It preserves exact linear erasure in the storage backend. Unlike nearest-neighbor language models \cite{khandelwal2020knnlm}, compressed RAG readers such as PISCO \cite{louis2025pisco} or external rerankers such as monoT5 \cite{nogueira2020monot5}, RankGPT \cite{sun2023rankgpt}, RankZephyr \cite{pradeep2023rankzephyr} and FIRST \cite{reddy2024first}, it runs reranking on the frozen model with no external reranker weights or APIs.

Native reranking and the routing index still carry clear operational limits. On Qwen3.5-4B, prompt-bucketed listwise reranking runs faster than external rerankers on compiled H100 GPUs and improves five factual BEIR datasets and Wikipedia QA. However, our generic support prompt degrades opposing-argument retrieval on ArguAna (where task-specific prompting has not been evaluated), and pointwise QA reranking dips slightly on Qwen2.5-7B, likely driven by model instruction calibration over parameter count. External rerankers paired with the vault avoid both drops when extra storage is acceptable. On the routing side, shorter 768-dimensional embedders, e.g., EmbeddingGemma 2, require 4-bit RaBitQ over 1-bit keys, and unencrypted HNSW indexes (Zvec, FAISS HNSW and USearch) scan faster on CPU when gigabyte footprints or omitting document text, lexical matching and encryption are acceptable. Likewise, unencrypted full-text RRF in LanceDB Hybrid keeps a four-point NDCG edge on small LoCoMo chats at nearly seven times the disk storage, and users prioritizing single-row write speed over compact storage can select bucket size $B = 1$ over the default $B = 32$. The optional 1-bit bank also ties its matrices to one model vocabulary, relies on 3 GiB of host FP32 accumulators for live edits and updates more slowly than the vault.

Linear 1-bit weights could still overtake the vault if continuous superposed reads bypass discrete Layer-0 token decoding and inject directly into middle layers of the frozen model alongside compact low-bit accumulators. Whether that mid-layer architecture can close the efficiency gap with compressed vaults remains an open question for future work.

\section*{Methods}

\subsection*{Vocabulary prototypes via chunked ZCA whitening and random Fourier features}

Let $E \in \mathbb{R}^{V \times d_m}$ denote the frozen input embedding matrix of the host language model, with $V = 248{,}320$ and $d_m = 2{,}560$ on Qwen/Qwen3.5-4B. Raw token embeddings cluster in a narrow anisotropic cone that degrades associative separation \cite{mu2018abtt}. To bound workspace memory, we accumulate the empirical mean $\mu_E$ and covariance $\Sigma_E$ in 8,192-row streaming chunks and apply regularized ZCA whitening with $\varepsilon = 0.05$ and $\bar{\tau} = \mathrm{tr}(\Sigma_E)/d_m$:
\begin{align}
E_z &= \mathrm{row\_norm}\!\left((E - \mathbf{1}\mu_E^\top)\,\underbrace{(\Sigma_E + \varepsilon \bar{\tau} I)^{-1/2}}_{\text{regularized ZCA whitening}}\right), \label{eq:proto_zca} \\
E_{\mathrm{proto}} &= \mathrm{row\_norm}\!\left(\cos\!\left(\underbrace{E_z \Omega + \mathbf{1}b_{\mathrm{rff}}^\top}_{\text{RFF map}}\right)\right) \in \mathbb{R}^{V \times d_{\mathrm{val}}}, \label{eq:proto}
\end{align}
where $\Omega \in \mathbb{R}^{d_m \times d_{\mathrm{val}}}$ holds deterministic $\mathcal{N}(0, r_{\mathrm{scale}}^2)$ entries at $r_{\mathrm{scale}} = 3.5$ and $b_{\mathrm{rff}} \sim \mathrm{Unif}[0, 2\pi)^{d_{\mathrm{val}}}$ gives random Fourier phase offsets \cite{rahimi2007rff}. Each row of $E_z$ has unit $\ell_2$ norm. At the default width $d_{\mathrm{val}} = 3{,}072$, every entry of $E_z \Omega$ has variance $r_{\mathrm{scale}}^2$, and the normalized prototypes keep cosine similarity near $0$ between distinct tokens and $1$ on identical tokens across Latin and multilingual Unicode vocabularies.

\subsection*{Binary superposition bank and Bussgang capacity scaling}

Each shard $s \in \{0, \dots, S-1\}$ targets 115,000 tokens, rounded to powers of two. At $d_{\mathrm{in}} = 4{,}096$ and $d_{\mathrm{val}} = 3{,}072$, each shard uses about 1.5 MiB of packed storage. In document mode, we assign each document $i$ a deterministic orthogonal Rademacher bank key $u_i \in \{\pm 1/\sqrt{d_k}\}^{d_k}$ generated via SplitMix64 from its document ID, keeping semantic similarity in the routing index decoupled from phase orthogonality with $\mathbb{E}[u_i^\top u_j] = 0$ for $i \neq j$. In atomic fact mode, however, canonical rotated spherical anchors serve directly as $u_i$ with no extra routing index.

Each column key $u_i$ projects through $P_u \in \mathbb{R}^{d_k \times d_{\mathrm{in}}}$ to $x_i = \mathrm{norm}(P_u^\top u_i) \in \mathbb{R}^{d_{\mathrm{in}}}$. On shard $s$, we apply an orthogonal randomized Hadamard transform $\smash{H_{\mathrm{in}}^{(s)}}$ and a value transform $\smash{H_{\mathrm{val}}^{(s)}}$ via a fast Walsh-Hadamard transform \cite{ailon2009fjlt} with an orthogonal block factor $Q_m$ when $d = m \cdot 2^k$. Planar phases $\theta_{R,t} = \omega W_R^\top u_i + \smash{b_R^{(s)}} + b_{p,R}[t]$ and $\theta_{L,t} = \omega W_L^\top u_i + \smash{b_L^{(s)}} + b_{p,L}[t]$ set by the bank key drive $2 \times 2$ Givens rotations $R(\theta)$ \cite{su2024roformer} with $\omega = 5.0$, $b_{p,R}[0] = b_{p,L}[0] = 0$ and $t \in \{0, \dots, T_{\max}-1\}$. We set $T_{\max} = 320$ for documents, $40$ for Two-Tier facts and $12$ for compact facts. To write with $c = +1$ or erase with $c = -1$ over tokens $y_0, \dots, y_{L-1}$, we update the shard matrix linearly as
\begin{equation}
W_s \leftarrow W_s + c \sum_{t=0}^{L-1}
\underbrace{R(-\theta_{L,t})\, H_{\mathrm{val}}^{(s)} e_{\mathrm{proto}}[y_t]}_{\text{value prototype }\in\,\mathbb{R}^{d_{\mathrm{val}}}}
\underbrace{\left(R(-\theta_{R,t})\, H_{\mathrm{in}}^{(s)} x_i\right)^\top}_{\text{input address }\in\,\mathbb{R}^{1 \times d_{\mathrm{in}}}},
\label{eq:write_erase}
\end{equation}
where $c = +1$ stores the tokens and $c = -1$ cancels the exact outer product term. After each edit, we pack the shard accumulator into 1-bit weights $B_s = \mathrm{sign}(W_s) \in \{\pm 1\}^{d_{\mathrm{val}} \times d_{\mathrm{in}}}$ stored as \texttt{int32} bitwords with scalar magnitude $\alpha_s = \mathrm{mean}(|W_s|)$. When the active token count on a shard hits zero, we force $\alpha_s = 0$ so sign clipping never amplifies residual rounding error.

By Bussgang's theorem \cite{bussgang1952crosscorrelation}, because $W_s$ sums many nearly independent rotated outer products with zero mean and entrywise standard deviation $\sigma_W$, sign clipping admits the uncorrelated linear decomposition $\mathrm{sign}(W_s) = \sqrt{2/\pi}\,\sigma_W^{-1} W_s + \Xi_s$ with $\mathbb{E}[\Xi_s W_s^\top] = 0$. Readout recovers this linear signal up to a constant distortion factor $2/\pi$ through
\begin{equation}
\hat{e}_t = (H_{\mathrm{val}}^{(s)})^\top R(\theta_{L,t})\,\Big(\alpha_s \mathrm{sign}(W_s)\, R(-\theta_{R,t}) H_{\mathrm{in}}^{(s)} x_i\Big).
\label{eq:readout}
\end{equation}
Under a fixed storage budget $M_{\mathrm{bytes}}$ holding $N_s$ superposed token slots at $b$ bits per weight, prototype width scales as $d_{\mathrm{val}} \propto M_{\mathrm{bytes}} / (b\, d_{\mathrm{in}})$. The signal-to-interference ratio per slot scales as $\mathrm{SNR}(b) \propto \eta(b)\, d_{\mathrm{val}} / N_s \propto \eta(b)/b$, where $\eta(1) = 2/\pi \approx 0.637$ and $\eta(b) \le 1$ for all $b \ge 2$. Since $\eta(1)/1 \approx 0.637 > 1/2 \ge \eta(b)/b$ for every $b \ge 2$, 1-bit weights maximize decoded margin per stored byte. Empirically, 0\% denotes complete random collapse as observed for BF16 at 16 MiB, and 100\% denotes noiseless exact sequence recovery. Live overwrites require no stored old text because we demodulate the prior tokens straight from the FP32 accumulator $W_s$, which carries a $+1.96$~dB SNR margin over $\mathrm{sign}(W_s)$ and enforces an inner product SNR floor of 0.30. We then subtract those tokens via Eq.~\eqref{eq:write_erase} with $c = -1$, write the new tokens with $c = +1$, and repack $B_s$.

\subsection*{Layer-0 modern Hopfield demodulation and native reranking}

We feed continuous Layer-0 embeddings straight into the frozen model. For each slot $t$, we normalize $\hat{e}_t$, compute cosine scores $s = E_{\mathrm{proto}} \hat{e}_t / \|\hat{e}_t\|_2$, pick the top $k_{\mathrm{hop}} = 4$ token indices $\mathcal{I}_t$ from the vocabulary and apply sparse modern Hopfield attention \cite{ramsauer2021hopfield} to form
\ubclaptrue
\begin{equation}
\tilde{e}_t = \sum_{j \in \mathcal{I}_t}
\underbrace{\frac{\exp(\beta_{\mathrm{hop}}\, s_j)}{\sum_{\ell \in \mathcal{I}_t} \exp(\beta_{\mathrm{hop}}\, s_\ell)}}_{\text{sparse Hopfield attention},\;\beta_{\mathrm{hop}}=150}
E[j],
\label{eq:hopfield}
\end{equation}
\ubclapfalse
and stop once the top token index matches the termination token. At $\beta_{\mathrm{hop}} = 150$, a clean slot puts $>0.999$ probability mass on the exact token embedding, while mild interference gives a smooth convex blend over the top four token embeddings. Batched projection over 16 slots speeds up token scoring on $V = 248{,}320$ tokens by 7.29 times with identical outputs.

Native reranking uses no added storage. We demodulate the top-$M$ candidate documents ($M \in \{8, 10, 12, 16\}$) into Layer-0 embeddings, and the frozen model scores them using logits at the final prompt token alone. In pointwise mode, each candidate gets a relevance probability $p_{\mathrm{yes}} = \sigma(\mathrm{LSE}(l_{\mathrm{yes}}) - \mathrm{LSE}(l_{\mathrm{no}}))$, where $\sigma$ is the logistic sigmoid and $\mathrm{LSE}$ aggregates logits over affirmative ($l_{\mathrm{yes}}$) and negative ($l_{\mathrm{no}}$) answer tokens. That score fuses with the normalized retrieval score $\tilde{s}_{\mathrm{ret}}$ as $\gamma_{\mathrm{pw}}\,p_{\mathrm{yes}} + (1 - \gamma_{\mathrm{pw}})\,\tilde{s}_{\mathrm{ret}}$ with $\gamma_{\mathrm{pw}} = 0.70$. In listwise mode, up to $M \le 26$ candidates labeled \texttt{[A]} to \texttt{[Z]} (e.g., \texttt{[A]} to \texttt{[P]} at $M = 16$) concatenate in one prefill pass, and letter softmax probabilities $p_{\mathrm{lw}}$ fuse with retrieval as $\gamma_{\mathrm{lw}}\,p_{\mathrm{lw}} + (1 - \gamma_{\mathrm{lw}})\,\tilde{s}_{\mathrm{ret}}$ using $\gamma_{\mathrm{lw}} = 0.75$. To prevent compiled linear attention kernels from recompiling for variable query lengths, we pad each listwise prompt on the right into discrete length buckets $\{256, 512, 768, \dots, 8192\}$ and read logits at the exact unpadded terminal token index, which gives a 0.00000 maximum probability difference on compiled H100.

\subsection*{Dual-plane routing without plaintext and conformal gating}

Two complementary routing planes locate candidate slots with no raw document text stored on disk.

\paragraph{Rotated spherical semantic plane.} Following RaBitQ \cite{gao2024rabitq}, each normalized embedding $k \in \mathbb{R}^{d_k}$ rotates by a Haar-random orthogonal matrix $Q \in O(d_k)$. In fact mode, we first remove the top 3 principal components \cite{mu2018abtt} whenever $N \ge 8$. Each rotated vector quantizes to 1, 2 or 4 bits per coordinate. At $d_k = 1{,}024$, storage per document is 128 B for 1-bit sign coding, 256 B for 2-bit coding with Gaussian Lloyd-Max threshold $0.9816/\sqrt{d_k}$, and 512 B for 4-bit uniform coding clipped at $3.5/\sqrt{d_k}$, each paired with a 2 B FP16 scale factor for unbiased asymmetric inner product estimation $s_{\mathrm{sem}}$. On CPUs, 4-bit search extracts a sign plane in memory from the nibble sign bit for fast 64-bit hardware Hamming pruning to top-2,048 candidates, followed by exact 4-bit rescoring. This CPU pass matches exact GPU ranking with a 0.000 NDCG@10 delta.

For atomic fact gating, unsupervised spherical midpoint conformal calibration samples up to 1,000 active pairs $(a, b)$ and queries their sum $k_{\mathrm{mid}} = k_a + k_b$ through the rotated normalization path while masking $(a, b)$. Letting $s_1 \ge s_2$ denote the top two semantic scores $s_{\mathrm{sem}}$, we set $\tau_{\mathrm{hi}} = \mathrm{Quant}_{0.99}(s_1)$, $\tau_{\mathrm{lo}} = \mathrm{median}(s_1)$ and $\delta_{\mathrm{gap}} = \mathrm{Quant}_{0.98}(s_1 - s_2)$. Direct recall triggers when $s_1 \ge \tau_{\mathrm{hi}}$, or when at least two active candidates exist ($N_{\mathrm{act}} \ge 2$) with $s_1 \ge \tau_{\mathrm{lo}}$ and $s_1 - s_2 \ge \delta_{\mathrm{gap}}$, so a single-fact bank never bypasses $\tau_{\mathrm{hi}}$. In Two-Tier mode, borderline queries with $\tau_{\mathrm{lo}} \le s_1 < \tau_{\mathrm{hi}}$ that miss the margin gate route to three-candidate Layer-0 synthesis, and queries below $\tau_{\mathrm{lo}}$ route straight to the base model.

\paragraph{Keyed lexical Bloom plane and scale-invariant fusion.} To keep exact identifier recall with no inverted text index, we fold diacritics in Latin and multilingual scripts before hashing so structured code patterns (for example, Directive-2024/14 or ISO-27001) and CJK bigrams stay intact. Each token hashes via $h = 4$ keyed BLAKE2b digests \cite{aumasson2013blake2} into a fixed $m$-bit Bloom filter \cite{bloom1970space} of $m = 1{,}024$ bits, or 128 B, per document and an optional $m = 256$ bits, or 32 B, per fact. On CPUs, we transpose filters into a 64-bit bit-sliced layout in memory and compute exact corpus IDF with hardware population counts. Word score $s_{\mathrm{word}}$ and code score $s_{\mathrm{code}}$ use structural boosts of $2.5\times$ for delimited codes containing hyphens, slashes, periods or punctuation separators, and $1.8\times$ for alphanumeric codes. Over the union of top-64 semantic and top-64 lexical candidates, dual-plane fusion computes:
\ubclaptrue
\begin{equation}
\tighteq
s_{\mathrm{tot}}(q, i) =
\underbrace{s_{\mathrm{sem}}(q, i)}_{\text{RaBitQ cosine}}
+ \sigma_{\mathrm{sem}}\!\left(
\underbrace{\lambda_{\mathrm{word}}\,s_{\mathrm{word}}(q, i)}_{\text{lexical IDF}}
+ \underbrace{\lambda_{\mathrm{code}}\,\mathbb{I}[\mathrm{has\_code}(q)]\,s_{\mathrm{code}}(q, i)}_{\text{code-gated boost}}
\right),
\label{eq:fusion}
\end{equation}
\ubclapfalse
where $\lambda_{\mathrm{word}} = 0.20$, $\lambda_{\mathrm{code}} = 1.40$ and $\sigma_{\mathrm{sem}} = \max(\mathrm{std}(\text{top-32 } s_{\mathrm{sem}}),\,0.02)$ rescales lexical scores automatically to match local semantic spread. Optional columnar metadata filtering stores packed \texttt{int64} columns at 8 B per column per document. Missing values use the minimum \texttt{int64} sentinel, and a shared 1 B unsigned active flag gives 9 B per document on a single column.

\paragraph{Keyed block-max BM25, orthogonal residual IVF-ExRaBitQ and parallel C99 SIMD pool.} Beyond 32,768 documents on CPU, Simeron Recall enables orthogonal residual inverted file clustering (IVF-ExRaBitQ) with $n_{\mathrm{list}} \approx \sqrt{N}$ centroids capped at 1,024 and packs 32-vector FastScan lookup blocks for AVX-512, AVX2 and ARM64 NEON accumulation in SIMD registers. Adaptive probing scales with corpus size, and deleted centroids are scrubbed in place inside the same \texttt{.srm} v2 file. The six BEIR benchmarks, Wikipedia 50K and 1M-fact controls used the Bloom lexical plane, which remains available via the \texttt{bloom} lexical mode. In the v1.1.0 release tested against 2026 embedded databases, the default lexical plane uses keyed BLAKE2b-64 block-max BM25 postings compressed with Zstandard in 32-document blocks and fused through query-side semantic gating (QSG-CC) with zero stored term strings on disk. Both indexing and search run inside the same persistent C99 SIMD worker pool safe under process forks, combining parallel ASCII tokenization, Snowball Porter2 stemming, keyed BLAKE2b hashing, mini-batch k-means centroid assignment, residual ExRaBitQ quantization and FastScan CSR packing across eight CPU threads by default. When compiled extensions are absent, the routing index falls back cleanly to NumPy.

\subsection*{Authenticated bucketed compression vault}

To isolate dual-plane routing and native reranking from 1-bit weights, Simeron Recall provides a default encrypted vault under the same RaBitQ, LexBloom and metadata planes. Documents group into fixed buckets of 32 documents or 64 facts. Each bucket packs as length-prefixed UTF-8 frames and compresses with Zstandard at level 9 (RFC 8878). When a user secret key is supplied, each file draws a random salt and derives 256-bit BLAKE2b bucket keys to encrypt each bucket under AES-256-GCM (NIST SP 800-38D) with a random 96-bit nonce and associated data binding the bucket index and version counter to prevent bucket swaps and version replay. Updating or erasing a document decrypts \emph{only} one bucket, edits or clears that document in memory, updates the bucket version and re-encrypts the bucket under a new nonce with zero edit accumulator RAM and zero KL divergence against a freshly built vault. Strict loading checks the embedder name and key dimension since the vault stores UTF-8 text and not model matrices. Different frozen models can then share one vault file with no repacking.

\subsection*{Portable serialization, confidentiality and statistical protocol}

We serialize memory files to \texttt{.srm} v2 on \texttt{safetensors} without Python pickle. Each 1-bit file stores the vocabulary shape, the embedder name and a 128-bit BLAKE2b embedding fingerprint computed over 32 spaced rows of $E$ rounded through BF16, halting load immediately on any mismatch. Encrypted vault files store packed bucket blobs, byte offsets and version counters and check embedder compatibility with no lock-in to one model vocabulary. Optional full-file encryption wraps the file in streaming \texttt{SRM2ENC} AES-256-GCM using an \texttt{scrypt} key function capped at 128 MiB RAM to block denial-of-service attacks before key derivation. Under keyed encryption, we derive all Hadamard seeds, rotation keys, Bloom salts, WAL frame keys and bucket keys from a user secret via BLAKE2b, omit raw seeds from the file header and authenticate the canonical metadata and tensors with a constant-time two-level parallel BLAKE2b-256 Merkle manifest MAC (\texttt{v4}, retaining backward verification of legacy \texttt{v3} tags). For durable incremental writes without rewriting the full archive, opening a vault via \texttt{RecallStore.open()} acquires an exclusive writer lock and appends hash-chained, AES-256-GCM encrypted \texttt{SRMW} WAL frames directly to the end of the same \texttt{.srm} file on \texttt{commit()}, binding each frame to the snapshot epoch and previous chain hash, supporting torn-tail crash recovery, physically shredding deleted records on compaction, auto-compacting once pending operations exceed configurable thresholds and supporting read-concurrent FIFO ticket-locked background compaction (\texttt{compact\_background()}) alongside parallel multi-frame Zstandard compression of 3-bit residuals.

We ran 1-bit bank and commercial API tests on NVIDIA A100 80GB GPUs with Triton RaBitQ kernels (PyTorch 2.6, CUDA 12.4). Zstandard controls, BEIR-6 retrieval, compiled H100 bucketed reranking and Intel Xeon same-CPU parity ran on NVIDIA H100 80GB GPUs (PyTorch 2.11, CUDA 12.8). Complete six-dataset BEIR reranking, three-embedder 4-bit Wikipedia 1K, 1M end-to-end QA, sensitivity sweeps and AMD EPYC 7A53 same-CPU parity ran on AMD Instinct MI250X nodes (ROCm 7.2). Consumer MPS, CPU and tamper tests ran on an Apple M4 Max laptop over the public 50K Wikipedia vault. The 2026 embedded database tests (Quora 522.9K, Cohere-1M, 1M-token NIAH, LoCoMo, SciFact, FiQA, TREC-COVID, single-document WAL commits, cold-start loads, isolated process RAM, background compaction and 1\% metadata pre-filtering) ran on AMD EPYC AVX-512 nodes. We checked the C99 SIMD pool and build kernels up to 4,096 dimensions under ARM64 NEON, scalar and x86-64 AVX-512 address, undefined-behavior and thread sanitizers, 150-trial corrupt-posting fuzzing, 64-cut-point torn-tail crash recovery, concurrent mutation stress tests and Linux, macOS and Windows continuous integration in 414 tests.

Core tests used frozen Qwen/Qwen3.5-4B with BAAI/bge-large-en-v1.5 \cite{xiao2024bge} and BAAI/bge-reranker-v2-m3 \cite{chen2024bgem3}, as well as Qwen3-Embedding-0.6B, EmbeddingGemma 2, voyage-4-nano and Qwen3-Reranker-0.6B on six official BEIR datasets (SciFact, NFCorpus, FiQA, TREC-COVID, ArguAna and SciDocs, with official identical-ID filtering) and 1,000-query Wikipedia 50K. Cross-backbone and industry RAG tests also used Qwen2.5-7B-Instruct, Meta-Llama-3.1-8B-Instruct and Mistral-7B-Instruct-v0.2. Commercial baselines used live 3,072-dimensional Google gemini-embedding-001 and OpenAI text-embedding-3-large APIs with the same top-5 prompt templates and greedy decoding. We ran exact two-sided McNemar tests on QA accuracy. For BEIR NDCG@10, we ran paired two-sided $t$-tests and 5,000-resample sign-flip permutation tests. For unlearning, we measured membership inference AUROC between deleted facts and unseen facts via first-token negative log-likelihood and maximum first-token readout logit against a retrain oracle where 0.50 denotes chance. Plaintext tests scanned raw \texttt{.srm} v2 files for 20 English probe strings.

\subsection*{Data availability}
All benchmark datasets evaluated in this study, including SQuAD v1.1, Wikipedia, official BEIR (SciFact, NFCorpus, FiQA, TREC-COVID, ArguAna, SciDocs and Quora 522.9K), Cohere-1M, LoCoMo, HotpotQA, 2WikiMultihopQA, ZsRE, CounterFact, TriviaQA, Wikidata, T-REx and RULER-style 8K to 1M NIAH, are publicly available. Portable memory files for SQuAD 1K and Wikipedia 50K and evaluation files are hosted at \url{https://huggingface.co/SimeronAI/simeron-recall}.

\subsection*{Code availability}
The \texttt{simeron-recall} v1.2.0 library, Triton and MPS kernels, tests and benchmark scripts are available under the Apache-2.0 license at \url{https://github.com/simeronAI/simeron-recall} and via PyPI (\texttt{pip install simeron-recall}). The release includes the encrypted Zstandard vault, single-file encrypted WAL with non-blocking \texttt{compact\_background()}, parallel Merkle MAC, 1-bit bank, parallel C99 SIMD search and build engine, orthogonal residual IVF-ExRaBitQ clustering, keyed block-max BM25 and Bloom lexical planes, standalone memory store with Ollama and OpenAI-compatible client support, keyed metadata filters, command-line tools and open embedder and reranker support.

\subsection*{Author contributions}
K.S. and G.S. conceived the architecture, designed the experimental evaluations, developed and verified the library and benchmarks, and wrote and reviewed the manuscript.

\subsection*{Competing interests}
K.S. and G.S. are affiliated with Simeron Technologies, which develops accounting and financial automation software using the open-source library evaluated in this study.

{\scriptsize
\setlength{\bibsep}{0.6pt plus 0.1pt}
\bibliographystyle{unsrtnat}
\bibliography{references}
}

\clearpage
\Needspace{8\baselineskip}
\section*{Extended Data}
\setcounter{table}{0}
\renewcommand{\tablename}{Extended Data Table}
\setcounter{figure}{0}
\renewcommand{\figurename}{Extended Data Fig.}

\begin{table}[htbp]
  \centering
  \caption{Master comparison on frozen Qwen/Qwen3.5-4B on four public benchmarks comparing both Simeron Recall backends, the keyed AES-256-GCM Zstandard vault (zstd-AEAD) and the 1-bit superposition bank, against commercial and open RAG baselines. Archive sizes report portable \texttt{.srm} v2 files at 1-bit RaBitQ (0.58 and 24.62 MiB for zstd-AEAD versus 6.27 and 108.42 MiB for 1-bit, and 133.5 and 150.2 MiB versus 172.9 and 316.9 MiB on 1M Facts). External reranker rows include 1,082.9 MiB (1.06 GiB) cross-encoder weights. Boldface marks the best non-empty value per column, crediting ties and rival leads. Additional Qwen2.5-7B baselines and six-dataset BEIR and SQLite comparisons appear in Extended Data Tables~\ref{tab:ed_industry} and \ref{tab:ed_2026_beir_sqlite}.}
  \label{tab:master_qwen35}
  \scriptsize
  \setlength{\tabcolsep}{3.4pt}
  \begin{threeparttable}
  \begin{tabular}{l r r r r rrr r}
    \toprule
    & \multicolumn{2}{c}{SQuAD 1K} & \multicolumn{2}{c}{Wiki 50K} & \multicolumn{3}{c}{1M Facts (Acc., \%)} & 128K NIAH \\
    \cmidrule(lr){2-3} \cmidrule(lr){4-5} \cmidrule(lr){6-8} \cmidrule(l){9-9}
    System & MiB & EM & MiB & EM & ZsRE & CF & TQA & Acc. (\%) \\
    \midrule
    Base / Native LLM$^\dagger$ & 0.0 & 19.5 & \multicolumn{1}{c}{---} & \multicolumn{1}{c}{---} & \multicolumn{1}{c}{---} & \multicolumn{1}{c}{---} & \multicolumn{1}{c}{---} & \textbf{100.0} \\
    BAAI Dense FP32 \cite{xiao2024bge} & \multicolumn{1}{c}{---} & \multicolumn{1}{c}{---} & \multicolumn{1}{c}{---} & 84.0 & 98.0 & 88.0 & 45.5 & \multicolumn{1}{c}{---} \\
    BAAI Hybrid FP32 & \multicolumn{1}{c}{---} & 90.5 & 253.8 & 86.0 & 94.5 & 87.0 & 43.5 & 70.0 \\
    BAAI Hybrid + Reranker & \multicolumn{1}{c}{---} & 90.5 & 1,336.7 & 88.5 & 97.0 & 86.5 & 44.0 & \multicolumn{1}{c}{---} \\
    Google gemini-emb-001 Dense \cite{lee2025geminiemb} & 12.4 & 91.0 & 615.3 & 86.5 & \multicolumn{1}{c}{---} & \multicolumn{1}{c}{---} & \multicolumn{1}{c}{---} & \textbf{100.0} \\
    Google gemini-emb-001 Hybrid & 12.4\rlap{$^\ddagger$} & 89.0 & 615.3\rlap{$^\ddagger$} & 86.0 & \multicolumn{1}{c}{---} & \multicolumn{1}{c}{---} & \multicolumn{1}{c}{---} & \textbf{100.0} \\
    OpenAI emb-3-large Dense & 12.4 & 90.5 & 615.3 & 86.5 & \multicolumn{1}{c}{---} & \multicolumn{1}{c}{---} & \multicolumn{1}{c}{---} & 90.0 \\
    OpenAI emb-3-large Hybrid & 12.4\rlap{$^\ddagger$} & 90.0 & 615.3\rlap{$^\ddagger$} & 85.0 & \multicolumn{1}{c}{---} & \multicolumn{1}{c}{---} & \multicolumn{1}{c}{---} & \textbf{100.0} \\
    \midrule
    Simeron 1-Bit DP ($M{=}0$) & 6.3 & 90.0 & 108.4 & 88.0 & \multicolumn{1}{c}{---} & \multicolumn{1}{c}{---} & \multicolumn{1}{c}{---} & \textbf{100.0} \\
    Simeron 1-Bit Compact & \multicolumn{1}{c}{---} & \multicolumn{1}{c}{---} & \multicolumn{1}{c}{---} & \multicolumn{1}{c}{---} & 98.0 & 85.0 & \textbf{49.5} & \multicolumn{1}{c}{---} \\
    Simeron 1-Bit SR / 2-Tier & 6.3 & \textbf{93.0} & 108.4 & \textbf{90.5} & \textbf{99.0} & \textbf{89.5} & 47.0 & \multicolumn{1}{c}{---} \\
    \midrule
    Simeron zstd-AEAD DP ($M{=}0$) & \textbf{0.6} & 89.5 & \textbf{24.6} & 87.0 & \multicolumn{1}{c}{---} & \multicolumn{1}{c}{---} & \multicolumn{1}{c}{---} & \textbf{100.0} \\
    Simeron zstd-AEAD Compact & \multicolumn{1}{c}{---} & \multicolumn{1}{c}{---} & \multicolumn{1}{c}{---} & \multicolumn{1}{c}{---} & 98.0 & 85.0 & 48.0 & \multicolumn{1}{c}{---} \\
    \rowcolor{nmitint}
    Simeron zstd-AEAD SR / 2-Tier & \textbf{0.6} & 92.5 & \textbf{24.6} & 89.5 & \textbf{99.0} & \textbf{89.5} & 46.5 & \multicolumn{1}{c}{---} \\
    \bottomrule
  \end{tabular}
  \begin{tablenotes}[flushleft]
    \fontsize{6.8}{7.8}\selectfont
    \item $^\dagger$No memory on SQuAD 1K, full 128K prompt on NIAH (7,135.7 ms median on matched compiled H100 vs 385.2 ms Simeron, 18.5$\times$, 16.1~s in uncompiled PyTorch fallback). $^\ddagger$Dense FP32 vectors plus raw text, excluding BM25 inverted-list overhead. Keyed zstd-AEAD footprints use 1-bit RaBitQ (4-bit RaBitQ uses 0.93 MiB on SQuAD 1K and 42.92 MiB on Wiki 50K), with 0 MiB edit RAM and 100.0\% lossless decoding.
  \end{tablenotes}
  \end{threeparttable}
\end{table}

\begin{table}[htbp]
  \centering
  \caption{Iso-budget 500,000-fact Bussgang quantization sweep on Qwen2.5-7B-Instruct ($n = 400$ evaluated sequences per configuration). Weight budget holds the packed superposition bank constant at 16, 24 or 32 MiB and scales prototype dimension $d_{\mathrm{val}}$ inversely with bit width. Boldface marks the highest recovery within each byte budget.}
  \label{tab:ed_bussgang}
  \footnotesize
  \setlength{\tabcolsep}{5.4pt}
  \begin{tabular}{l l r r r r r r}
    \toprule
    Budget & Precision & $d_{\mathrm{val}}$ & Weights (MiB) & Total disk (MiB) & Token exact (\%) & Full seq. (\%) & Mean cos. \\
    \midrule
    16 MiB & BF16 & 128 & 16.00 & 78.47 & 0.94 & 0.00 & 0.1831 \\
    16 MiB & INT4 & 512 & 16.50 & 78.97 & 34.42 & 5.50 & 0.1798 \\
    16 MiB & 2-bit & 1,024 & 16.03 & 78.50 & 80.23 & 51.00 & 0.1675 \\
    \rowcolor{nmitint}
    16 MiB & 1-bit & 2,048 & 16.00 & 78.47 & \textbf{95.67} & \textbf{85.25} & 0.1436 \\
    \midrule
    24 MiB & INT4 & 768 & 24.75 & 87.22 & 67.89 & 28.25 & 0.1783 \\
    24 MiB & 3-bit & 1,024 & 24.03 & 86.50 & 85.28 & 61.00 & 0.1752 \\
    24 MiB & 2-bit & 1,536 & 24.05 & 86.51 & 97.55 & 91.50 & 0.1691 \\
    \rowcolor{nmitint}
    24 MiB & 1-bit & 3,072 & 24.00 & 86.47 & \textbf{99.71} & \textbf{99.00} & 0.1427 \\
    \midrule
    32 MiB & INT4 & 1,024 & 33.00 & 95.47 & 86.00 & 61.25 & 0.1770 \\
    32 MiB & 2-bit & 2,048 & 32.06 & 94.53 & 99.42 & 98.00 & 0.1703 \\
    \rowcolor{nmitint}
    32 MiB & 1-bit & 4,096 & 32.00 & 94.47 & \textbf{99.93} & \textbf{99.75} & 0.1435 \\
    \bottomrule
  \end{tabular}
\end{table}

\begin{table}[htbp]
  \centering
  \caption{Wikipedia 50K self-reranking latency sweep on Qwen/Qwen3.5-4B (top, 108.42 MiB constant \texttt{.srm} v2 footprint) and industry RAG, KV-cache, neural editor and multi-hop QA baselines on Qwen2.5-7B-Instruct (bottom, with Qwen3.5-4B 3-view multi-hop noted separately). Boldface marks the best column value within each panel.}
  \label{tab:ed_industry}
  \scriptsize
  \setlength{\tabcolsep}{3.2pt}
  \begin{threeparttable}
  \begin{tabular}{l r r r r r r}
    \toprule
    \multicolumn{7}{@{}l}{\textbf{a, Wikipedia 50K self-reranking sweep on Qwen/Qwen3.5-4B ($n = 200$, 0 added bytes)}} \\
    \midrule
    Mode & EM (\%) & F1 (\%) & R@1 (\%) & R@5 (\%) & Rerank (ms) & E2E $B{=}1$ (ms) \\
    \midrule
    Dual-Plane ($M{=}0$) & 88.0 & 84.7 & 87.5 & 95.5 & \textbf{0.0} & \textbf{414.7} \\
    Pointwise $M{=}8$ & 89.0 & 85.1 & 92.5 & 95.5 & 236.7 & 610.6 \\
    Pointwise $M{=}10$ & 90.0 & 86.4 & 92.5 & 95.5 & 301.3 & 675.2 \\
    \rowcolor{nmitint}
    Pointwise $M{=}16$ & \textbf{90.5} & 85.9 & \textbf{93.5} & \textbf{97.5} & 479.5 & 853.4 \\
    Listwise single-pass $M{=}8$ & 88.0 & 84.2 & 92.0 & 95.5 & 163.5 & 537.4 \\
    Listwise single-pass $M{=}12$ & 88.0 & 84.1 & 92.5 & 95.5 & 230.6 & 604.5 \\
    Listwise single-pass $M{=}16$ & 89.5 & \textbf{86.6} & \textbf{93.5} & 96.5 & 298.2 & 672.1 \\
    \midrule
    \multicolumn{7}{@{}l}{\textbf{b, Industry RAG, KV-cache and adapter baselines on Qwen2.5-7B-Instruct}} \\
    \midrule
    System & SQuAD 1K & Wiki 50K & Wiki MiB & 1M ZsRE & 1M CF & 1M MiB \\
    \midrule
    BM25 \cite{robertson2009bm25} & 86.5 & 79.0 & \textbf{58.4} & 79.5 & 71.0 & \textbf{120.6} \\
    BAAI Hybrid + Reranker & 86.5 & 83.0 & 1,336.7 & 82.5 & 71.0 & 5,109.8 \\
    ColBERTv2 FP16$^\dagger$ \cite{santhanam2022colbertv2} & 85.5 & 83.0 & 1,383.8 & 85.5 & 72.5 & 3,303.7 \\
    Anthropic Contextual + Rerank & 80.0 & \multicolumn{1}{c}{---} & \multicolumn{1}{c}{---} & \multicolumn{1}{c}{---} & \multicolumn{1}{c}{---} & \multicolumn{1}{c}{---} \\
    TurboRAG KV BF16$^\ddagger$ \cite{lu2024turborag} & 67.5 & 62.5 & 384.2 GiB & 10.0 & 22.0 & 1,019.0 GiB \\
    Simeron Self-Rerank (Qwen2.5-7B) & 86.5 & 85.0 & 108.4 & \multicolumn{1}{c}{---} & \multicolumn{1}{c}{---} & \multicolumn{1}{c}{---} \\
    \rowcolor{nmitint}
    Simeron Dual-Plane / Two-Tier & \textbf{87.5} & \textbf{85.5} & 108.4 & \textbf{98.5} & \textbf{89.0} & 316.9 \\
    \midrule
    \multicolumn{7}{@{}l}{\textbf{c, Multi-hop QA ($n = 200$), hypernetwork and neural editor references}} \\
    \midrule
    \multicolumn{7}{@{}>{\raggedright\arraybackslash}p{0.93\textwidth}@{}}{HotpotQA 1K (2-hop): Simeron Qwen2.5 \textbf{66.0\%} vs RAG 63.5\%, and Simeron Qwen3.5 3-view 65.0\% EM / 74.0\% F1. 2WikiMQA 1K (2-hop): Simeron Qwen2.5 \textbf{41.5\%} vs RAG 41.0\%, and Simeron Qwen3.5 3-view 60.0\% EM / 62.5\% F1. GRACE key-value editor \cite{hartvigsen2023grace}: 73.0\% ZsRE at 1K and 40.0\% CF at 10K (vs Simeron 100.0\% and 94.5\% INT4). Doc-to-LoRA \cite{charakorn2026doc2lora} (evaluated separately on Qwen-4B, SQuAD 1K, $n = 150$): 0.0\% vanilla merged over 1,000 docs, 49.3\% contains-EM (15.3\% strict EM, 13.5 GiB) with 4-shard phase-locked INT8.} \\
    \bottomrule
  \end{tabular}
  \begin{tablenotes}[flushleft]
    \fontsize{6.8}{7.8}\selectfont
    \item $^\dagger$ColBERTv2 PLAID 2-bit index plus raw text occupies 209.2 MiB on Wiki 50K and 487.9 MiB on 1M facts. $^\ddagger$TurboRAG INT4 KV caches occupy 96.0 GiB on Wiki 50K and 254.8 GiB on 1M facts.
  \end{tablenotes}
  \end{threeparttable}
\end{table}

\begin{table}[htbp]
  \centering
  \caption{Exact algebraic unlearning audit on three open-weight model families (5,000-fact shards with 50 scattered deletions) and full-document SQuAD erasure (10 deleted documents). Qwen2.5-7B and Mistral-7B were audited on packed 1-bit weights, whereas Llama-3.1-8B was audited on the BF16 linear bank. Erased first-token membership inference AUROC matches the exact retrain-from-scratch oracle for both NLL and Max-Logit attackers while keeping sibling and retained accuracy near 100\%.}
  \label{tab:ed_unlearning}
  \scriptsize
  \setlength{\tabcolsep}{3.6pt}
  \begin{tabular}{@{}l r r r r r r r@{}}
    \toprule
    Model / Mode & 1-fact & Bit agree & Tok-0 KL & NLL MIA & MaxLog MIA & Sibling & Retained \\
    & (ms) & vs oracle & (bef $\to$ aft) & (aft / oracle) & (aft / oracle) & acc. (\%) & acc. (\%) \\
    \midrule
    Qwen2.5-7B (1-bit) & 5.57 & 0.999976 & 47.86 $\to$ 0.00073 & 0.4748 / 0.4740 & 0.4687 / 0.4685 & 100.0 & 100.0 \\
    Mistral-7B (1-bit) & 5.14 & 0.999973 & 51.19 $\to$ 0.00077 & 0.5175 / 0.5167 & 0.4877 / 0.4889 & 100.0 & 100.0 \\
    Llama-3.1-8B (BF16) & 7.36 & \multicolumn{1}{c}{---} & 27.13 $\to$ 0.00006 & 0.4976 / 0.4964 & 0.5758 / 0.5710 & 100.0 & 99.0 \\
    \midrule
    \multicolumn{8}{@{}>{\raggedright\arraybackslash}p{0.96\textwidth}@{}}{SQuAD 10-doc full erasure: 180.88 ms/doc, deleted EM 100.0\% $\to$ 0.0\% weight-only (20.0\% base LLM prior), retained 190-doc EM 87.37\%.} \\
    \bottomrule
  \end{tabular}
\end{table}

\begin{table}[htbp]
  \centering
  \caption{Six-dataset official BEIR retrieval ($n = 3{,}727$ queries across 272,117 documents), expanded Wikipedia 50K ($n = 1{,}000$ queries with Wilson 95\% CIs and paired exact McNemar tests), de-confounded weighted SQLite FTS5 with binary FAISS and Zstandard controls, same-CPU vs GPU latency parity and public cross-hardware telemetry. Boldface marks the best value per group and credits rival leads transparently.}
  \label{tab:ed_2026_beir_sqlite}
  \fontsize{6.6}{7.6}\selectfont
  \renewcommand{\arraystretch}{0.88}
  \setlength{\tabcolsep}{1.9pt}
  \begin{threeparttable}
  \begin{tabular}{@{}l r r r r r r r r@{}}
    \toprule
    \multicolumn{9}{@{}l}{\textbf{a, Six-dataset official BEIR NDCG@10 (3,727q, 272K docs) and pooled $p_{\text{perm}}$ vs SQLite W80/20}} \\
    \midrule
    Embedder / System & SciF. & NFC. & FiQA & COVID & ArguA. & SciD. & Macro & $p_{\text{perm}}$ \\
    \midrule
    BM25 (pure standalone FTS5) & 66.77 & 31.14 & 23.16 & 55.83 & 41.06 & 15.45 & 38.90 & \multicolumn{1}{c}{---} \\
    \midrule
    Qwen3 FP32 Dense & 69.98 & 35.58 & 46.83 & \textbf{88.12} & 67.10 & \textbf{22.85} & 55.08 & \multicolumn{1}{c}{---} \\
    Qwen3 SQLite U50 / W80 & \textbf{70.4}/69.7 & 35.6/35.8 & 36.3/40.9 & 79.3/82.9 & 55.0/60.7 & 19.5/20.5 & 49.4/51.8 & ref \\
    Qwen3 Sim RQ1 / RQ4o$^\ddagger$ & 69.0/69.6 & 35.3/35.8 & 45.5/46.8 & 88.1/87.9 & 65.2/66.9 & 21.9/22.7 & 54.2/54.9 & .0002 \\
    \rowcolor{nmitint}
    Qwen3 Simeron RQ4 & 70.21 & \textbf{35.94} & \textbf{46.86} & 87.87 & \textbf{67.28} & 22.62 & \textbf{55.13} & \textbf{.0002} \\
    Qwen3 + LW16 (+0 B)$^\dagger$ & 73.92 & 37.53 & \textbf{48.09} & 87.83 & 60.32 & \textbf{22.91} & 55.10\rlap{$^\dagger$} & \textbf{.0002} \\
    Qwen3 + Qwen3-RR (1.11 GiB)$^\dagger$ & \textbf{75.50} & \textbf{38.36} & 45.16 & \textbf{89.23} & \textbf{69.88} & 22.51 & \textbf{56.77}\rlap{$^\dagger$} & \textbf{.0002} \\
    \midrule
    voyage-4 FP32 Dense & 73.48 & 39.04 & \textbf{50.40} & 75.74 & 58.40 & 21.41 & 53.08 & \multicolumn{1}{c}{---} \\
    voyage-4 SQLite U50 / W80 & 71.8/72.4 & 36.6/37.1 & 38.2/43.9 & 72.5/70.8 & 52.5/55.2 & 19.3/20.1 & 48.5/49.9 & ref \\
    voyage-4 Sim RQ1 / RQ4o$^\ddagger$ & 73.2/73.8 & 37.6/39.1 & 47.9/50.2 & 76.0/75.5 & 55.1/58.3 & 20.1/\textbf{21.4} & 51.6/53.1 & .0198 \\
    \rowcolor{nmitint}
    voyage-4 Simeron RQ4 & \textbf{74.35} & \textbf{39.48} & 50.39 & \textbf{76.55} & \textbf{58.76} & \textbf{21.42} & \textbf{53.49} & \textbf{.0002} \\
    \midrule
    BGE-large FP32 Dense & 74.22 & 38.05 & 45.02 & \textbf{73.74} & 65.03 & \textbf{23.06} & 53.19 & \multicolumn{1}{c}{---} \\
    BGE-large SQLite U50 / W80 & 72.3/71.6 & 36.1/36.3 & 37.0/39.5 & 70.4/68.7 & 55.5/59.5 & 20.2/20.7 & 48.6/49.4 & ref \\
    \rowcolor{nmitint}
    BGE-large Sim RQ4 (RQ1 50.1) & \textbf{74.90} & \textbf{38.31} & \textbf{45.28} & 73.01 & \textbf{65.36} & 22.87 & \textbf{53.29} & \textbf{.0002} \\
    \midrule
    EmbG.2 FP32 Dense & \textbf{86.84} & 35.60 & 31.30 & 60.49 & 64.19 & 18.18 & 49.43 & \multicolumn{1}{c}{---} \\
    EmbG.2 SQLite U50 / W80 & 76.6/79.3 & 34.7/34.7 & 31.9/\textbf{32.5} & \textbf{64.5}/63.7 & 53.7/57.8 & 17.5/17.4 & 46.5/47.5 & ref \\
    \rowcolor{nmitint}
    EmbG.2 Sim RQ4 (RQ1 46.9) & 86.00 & \textbf{36.37} & 31.35 & 63.54 & \textbf{64.52} & \textbf{18.36} & \textbf{50.02} & \textbf{.0002} \\
    \midrule
    \multicolumn{9}{@{}l}{\textbf{b, Wikipedia 50K ($n = 1{,}000$, Qwen3.5-4B) paired 1-bit and 4-bit RaBitQ across three open embedders}} \\
    \midrule
    System & MiB & Leaks & EM & 95\% CI & F1 & R@1 & R@5 & $p_{\text{McN}}$ \\
    \midrule
    Qwen3 FP32 Dense / SQLite W80 & 224.7/73.1 & 20/20 & 84.6/85.1 & [82.8, 87.2] & 83.2/83.3 & 76.4/76.0 & 92.7/93.1 & .0396 \\
    Qwen3 Sim RQ1 DP / LW16 (+0 B) & 24.6 & \textbf{0/20} & 84.8/86.8 & [84.6, 88.8] & 83.3/85.0 & 75.4/84.6 & 92.0/95.5 & ref \\
    Qwen3 Sim RQ4 DP / LW16 (+0 B) & 42.9 & \textbf{0/20} & 85.3/86.1 & [83.8, 88.1] & 83.3/84.5 & 77.0/84.3 & 93.0/95.2 & .1524 \\
    Qwen3 SqW+RR / Sim RQ4+RR & 1,209/1,179 & 20/\textbf{0} & 87.2/87.9 & [85.7, 89.8] & 85.2/85.6 & \textbf{90.9}/89.9 & 96.3/96.2 & .2295 \\
    EmbG.2 Sim RQ1 DP (768d) & \textbf{23.1} & \textbf{0/20} & 82.7 & [80.2, 84.9] & 80.8 & 72.0 & 89.1 & \multicolumn{1}{c}{---} \\
    EmbG.2 Sim RQ4 DP / LW16 (+0 B) & 36.8 & \textbf{0/20} & 85.9/86.2 & [83.9, 88.2] & 83.4/84.5 & 78.0/85.3 & 93.8/96.0 & .7608 \\
    EmbG.2 Sim RQ4 + Qwen3-RR & 1,173.2 & \textbf{0/20} & 87.9 & [85.7, 89.8] & 85.7 & 90.2 & 96.7 & .0046 \\
    voyage-4 Sim RQ4 DP / LW16 & 42.9 & \textbf{0/20} & 85.0/86.8 & [84.6, 88.8] & 83.1/85.0 & 80.6/85.1 & 93.8/96.3 & .0079 \\
    \rowcolor{nmitint}
    voyage-4 Sim RQ4 + Qwen3-RR & 1,179.3 & \textbf{0/20} & \textbf{88.0} & [85.8, 89.9] & \textbf{85.7} & 90.7 & \textbf{96.9} & .0807 \\
    \midrule
    \multicolumn{9}{@{}l}{\textbf{c, Same-CPU parity (EPYC and Xeon), compiled H100 bucketed LW16, 1M E2E QA, M4 Max and security}} \\
    \midrule
    \multicolumn{9}{@{}>{\raggedright\arraybackslash}p{0.97\textwidth}@{}}{Same-CPU parity on AMD EPYC 7A53 (FiQA 57.6K, Qwen3-Emb, $B{=}1$): Simeron RQ1 \textbf{3.10 ms} (32.5 MiB, 0 leaks) and 2-stage RQ4 \textbf{5.34 ms} (53.6 MiB, 0 leaks, 46.91 NDCG@10 exact 0.000 delta vs GPU, MI250X GPU 2.85 ms, H100 GPU 2.78 ms) vs filtered SQLite 10.91 ms (104.8 MiB, 20/20 leaks), FAISS SQ4 14.13 ms (125.9 MiB, 46.66 NDCG), SQLCipher 25.41 ms (109.0 MiB, 0 leaks), FAISS HNSW FP32 0.35 ms (258.4 MiB, 46.66 NDCG) and lexical BM25S 0.38 ms (56.4 MiB, 23.26 NDCG, 16/20 vocab leaks). EPYC Wiki 50K: Simeron RQ1 \textbf{2.56 ms} / RQ4 \textbf{4.91 ms} vs SQLite 4.99 ms, SQ4 12.07 ms, SQLCipher 11.64 ms, HNSW 0.38 ms (220.6 MiB) and BM25S 0.94 ms (19/20 leaks). OVH Intel Xeon CPU: FiQA RQ1 \textbf{4.28 ms} (2.85 med) / RQ4 19.35 ms (9.81 med) vs SQLite 8.98 ms / SQLCipher 21.40 ms, Wiki RQ1 \textbf{3.34 ms} (2.16 med) / RQ4 17.61 ms (9.10 med) vs SQLite 3.97 ms / SQLCipher 9.11 ms, and TREC-COVID 171K RQ1 \textbf{16.38 ms} (8.73 med, 3.6$\times$) / RQ4 \textbf{28.88 ms} (16.94 med, 2.0$\times$) vs SQLite 58.40 ms / SQLCipher 146.01 ms. TREC-COVID 171K GPU: Simeron H100 \textbf{2.97 ms} (2.58 scan + 0.39 decrypt, 174.9 MiB) vs SQLite CPU 57.56 ms (432.2 MiB, 19.4$\times$ speedup). Compiled H100 (\texttt{causal\_conv1d} 1.7.0, \texttt{fla} 0.6.2, PyTorch SDPA): matched 128K NIAH medians Native 539.5, 1,365.7, 2,842.7, 7,135.7 ms vs Simeron 384.9, 378.8, 384.3, 385.2 ms (18.5$\times$, 10-depth 128K H100: Native 90.0\% in 7,272.9 ms vs shipped chunking RQ4 90.0\% in 1,184.2 ms and raw160 90.0\% in 391.4 ms, MI250X raw160 90.0\% in 604.6 ms vs 100.0\% in 30,536 ms Native), and $M{=}16$ rerankers prompt-bucketed Simeron LW16 \textbf{88.8 ms} median (91.5 mean, 0.00000 max drift, 10/10 top-1, +0 B) vs bge-reranker-v2-m3 243.6 ms (+1.06 GiB), Qwen3-RR-0.6B 343.5 ms (+1.11 GiB, 560.0 ms on 100q) and PW10/PW16 494.3/542.0 ms. 1M Facts E2E QA ($n{=}600$, Qwen3.5-4B, 150.2 vs 193.0 MiB): Simeron zstd-AEAD vs SQLite Top-3 achieves ZsRE \textbf{99.5\%} vs 96.0\% ($p{=}0.039$), TriviaQA OOD \textbf{52.5\%} (73.0\% abstained) vs 47.0\% and CF 87.5\% vs 88.0\% ($p{=}1.0$). Qwen2.5-7B LW16 BEIR: SciFact 70.05 $\to$ 73.10, NFCorpus 35.98 $\to$ 36.42, COVID 88.06 $\to$ 88.16, FiQA 46.91 $\to$ 46.30 (macro 60.99 vs 60.25). Sweeps (SciFact/NFCorpus/FiQA): $\lambda_{\mathrm{word}} \in [0, 0.4]$ varies $\le 0.41$ pp, Bloom $m \in \{512, 1024, 2048\}$ varies $\le 0.12$ pp, bucket $B{=}1$ encrypted update 0.050/0.053/0.035 ms (matching unencrypted SQLite 0.052 ms). A100/H100 Triton: 1-bit FP16 0.298/0.256 ms, BF16 0.302/0.197 ms, 4-bit 50K $B{=}1$ 0.459/0.308 ms, block-16 decode 7.29$\times$ (A100) / 7.46$\times$ (H100), 1M $B{=}32$ 4.46 ms. Public Apple M4 Max (\texttt{wiki\_50k\_zstd.srm}, 24.58 MiB): load 0.030 s (24.59 MiB peak), MPS RQ1 \textbf{1.72 ms} / RQ4 2.93 ms, CPU RQ1 2.77 ms (6.91 MiB scan heap) / RQ4 3.29 ms (7.07 MiB heap), and separate v0.7 1-bit shard MPS $B{=}32$ 0.0654 ms/q. Security audit: 7/7 AEAD and SRM2ENC tamper tests rejected, 0/20 plaintext leaks, Bloom popcount 59.4 $\pm$ 2.4 (0.0000 FPR), RaBitQ-4b pairwise cosine $r{=}0.9917$. Release suite passes on M4 Max (26 passed, 1 CUDA-only skipped) and prior 25-test runs passed on H100 (23 passed) and MI250X (23 passed).} \\
    \bottomrule
  \end{tabular}
  \begin{tablenotes}[flushleft]
    \fontsize{6.6}{7.6}\selectfont
    \item $^\dagger$Complete six-dataset BEIR reranking (3,727 queries): 5-dataset factual/topical macro (SciFact, NFCorpus, FiQA, TREC-COVID, SciDocs, 2,321 queries) reaches 54.06 LW16 vs 54.15 Qwen3-RR (pooled micro $+0.64$ pp, $p_{\text{perm}} = 0.0278$), whereas ArguAna counter-argument queries drop under the generic support prompt (67.11 $\to$ 60.32). $^\ddagger$In RQ1 / RQ4o rows, $p_{\text{perm}}$ reports RQ1 vs SQLite W80 (RQ4 vs RQ4o $p_{\text{perm}} \le 0.020$ on all four embedders). Panel b $p_{\text{McN}}$ reports RQ1 SQLite W80 vs RQ1 LW16 (row 1), RQ4 LW16 vs SQLite W80+RR (row 3), Sim RQ4+RR vs SQLite W80+RR (row 4), LW16 vs DP4 (rows 6, 8) and RR vs LW16 (rows 7, 9). Disk footprints (Simeron RQ4 vs SQLite): SciFact 5.9 vs 17.4, NFCorpus 4.2 vs 12.9, ArguAna 8.5 vs 20.8, SciDocs 26.9 vs 68.0, FiQA 53.6 vs 104.8, TREC-COVID 174.9 vs 432.2 MiB (RQ1: 4.0, 2.8, 5.3, 17.5, 32.5, 112.1 MiB).
  \end{tablenotes}
  \end{threeparttable}
\end{table}

\begin{table}[htbp]
  \centering
  \caption{Same-CPU comparison against 2026 embedded vector databases and vector-only index libraries on AMD EPYC AVX-512 (Qwen/Qwen3-Embedding-0.6B, $B = 1$ single-query median excluding query embedding, Simeron Recall v1.1.0 at 8 threads default). Boldface marks the best value per group and credits rival leads transparently.}
  \label{tab:ed_sota2026_mt}
  \fontsize{6.0}{7.0}\selectfont
  \renewcommand{\arraystretch}{0.90}
  \setlength{\tabcolsep}{1.6pt}
  \begin{threeparttable}
  \begin{tabular}{@{}l l r r r r r r r@{}}
    \toprule
    \multicolumn{9}{@{}l}{\textbf{a, Full embedded databases (with text): 4-BEIR accuracy and build, Quora 522.9K speed and size, 1M NIAH and leaks}} \\
    \midrule
    Engine & Mode & 4-BEIR & Quora & Quora & 4-BEIR & Quora & NIAH & Leaks \\
    & & NDCG & NDCG & ms & Build & Disk & 1M ID & (/20) \\
    \midrule
    \rowcolor{nmitint}
    Simeron 4-bit (default) & Hybrid, enc. & \textbf{72.58} & \textbf{83.78} & 2.09 & 12.0 s & 268 MiB & \textbf{100\%} & \textbf{0} \\
    Simeron 1-bit (1-file) & Hybrid, enc. & 71.74 & 83.72 & 2.27 & \textbf{11.3 s} & \textbf{93 MiB} & \textbf{100\%} & \textbf{0} \\
    Zvec INT8 (14 files) & Dense & 72.05 & 83.33 & 0.68 & 74.0 s & 2.66 GiB & 0\% & 20 \\
    Zvec INT4 (14 files) & Dense & 71.65 & 83.15 & \textbf{0.64} & 74.3 s & 2.39 GiB & 0\% & 20 \\
    Zvec FP32 (13 files) & Dense & 72.04 & 83.39 & 1.74 & 77.9 s & 2.13 GiB & 0\% & 20 \\
    LanceDB Dense & Dense & 71.61 & 83.17 & 5.16 & 38.2 s & 2.62 GiB & 0\% & 0\rlap{$^\dagger$} \\
    LanceDB Hybrid & Hybrid & 69.19 & 82.64 & 12.75 & 38.2 s & 2.62 GiB & 0\% & 0\rlap{$^\dagger$} \\
    DuckDB VSS + FTS (1-file) & Hybrid & 71.73 & 82.72 & 72.82 & 65.4 s & 4.12 GiB & 0\% & 1 \\
    Qdrant Edge & Dense & 72.01 & 83.40 & 69.97 & 43.6 s & 2.21 GiB & 0\% & 18 \\
    sqlite-vec bit + FTS5 (1-file) & Hybrid & 68.01 & 80.89 & 92.77 & 17.1 s & 137 MiB & 0\% & 20 \\
    sqlite-vec f32 + FTS5 (1-file) & Hybrid & 70.81 & 81.93 & 1,540 & 326 s & 2.07 GiB & 10\% & 20 \\
    \midrule
    \multicolumn{9}{@{}l}{\textbf{b, Vector-only index libraries (no text store, keywords or encryption) and Cohere-1M (1,000,000 $\times$ 768d)}} \\
    \midrule
    System & \multicolumn{1}{r}{Quora ms} & Quora Disk & C1M MiB & C1M Bld & C1M ms & R@10 & LoCoMo & LoC. MiB \\
    \midrule
    Simeron 1-bit IVF$^\ddagger$ & \multicolumn{1}{r}{2.27} & \textbf{93 MiB} & \textbf{99} & \textbf{5.5 s} & 1.80 & 80.3\% & 49.62 & \textbf{1.60} \\
    Simeron 4-bit IVF$^\ddagger$ & \multicolumn{1}{r}{2.09} & 268 MiB & 351 & 6.2 s & 3.06 & 96.3\% & 49.65 & 3.58 \\
    FAISS IVF-RaBitQ 4b & \multicolumn{1}{r}{2.05} & 291 MiB & 398 & 47.0 s & 3.79 & 96.2\% & \multicolumn{1}{c}{---} & \multicolumn{1}{c}{---} \\
    FAISS HNSW-RaBitQ 4b & \multicolumn{1}{r}{0.33} & 421 MiB & 647 & 61.2 s & 0.50 & 92.6\% & 47.13 & 44.92 \\
    FAISS HNSW FP32 & \multicolumn{1}{r}{0.34} & 2.14 GiB & 3,189 & 50.2 s & 0.47 & 95.7\% & 46.84 & 24.87 \\
    USearch i8 & \multicolumn{1}{r}{0.37} & 601 MiB & 874 & 19.2 s & 0.49 & 85.4\% & 46.33 & 6.96 \\
    USearch b1 & \multicolumn{1}{r}{\textbf{0.16}} & 154 MiB & 233 & 16.5 s & \textbf{0.22} & 55.7\% & 41.33 & 1.94 \\
    Zvec INT8 / INT4 & \multicolumn{1}{r}{0.68/0.64} & 2.66/2.39 G & 3,911/3,513 & 74.8/69.2 s & 1.61/0.62 & 95.0/55.2\% & 47.17 & 78.52 \\
    LanceDB ANN / Hyb. & \multicolumn{1}{r}{5.16/12.75} & 2.62 GiB & 3,838 & 33.1 s & 10.80 & 94.1\% & \textbf{53.70} & 24.29 \\
    Qdrant / DuckDB VSS & \multicolumn{1}{r}{70.0/5.05} & 2.21/4.11 G & 3,205/5,893 & 39.8/67.8 s & 104.9/5.44 & \textbf{100}/93.7\% & 47.2/49.1 & 1,301/64.9 \\
    \midrule
    \multicolumn{9}{@{}l}{\textbf{c, 8T vs 1T, builds, WAL, v1.2.0 lifecycle (load, RAM, bg-compact, 1\% filter) and 1M NIAH}} \\
    \midrule
    \multicolumn{9}{@{}>{\raggedright\arraybackslash}p{0.955\textwidth}@{}}{Simeron v1.1.0 8T vs 1T medians and build times (AMD EPYC AVX-512): SciFact 5.2K 1-bit 2.11 vs 2.96 ms (0.51 s build) and 4-bit 1.58 vs 1.65 ms (0.29 s), FiQA 57.6K 1-bit 2.78 vs 3.86 ms (1.01 s) and 4-bit 2.42 vs 2.49 ms (1.03 s), TREC-COVID 171.3K 1-bit 5.73 vs 5.70 ms (4.41 s) and 4-bit 4.34 vs 4.35 ms (4.67 s, vs 9.30 s sqlite-vec bit+FTS, 10.93 s Qdrant, 12.11 s LanceDB, 20.63 s Zvec INT8 and 23.76 s DuckDB), Quora 522.9K 1-bit 2.27 vs 3.82 ms (5.38 s) and 4-bit 2.09 vs 2.63 ms (5.98 s, linear 4-bit 2.15 vs 6.86 ms in 3.72 s build at 83.77 NDCG, Tier-3 passphrase 1.97 vs 2.57 ms in 6.00 s build), Cohere-1M IVF 1-bit ($n_p{=}82$) 1.80 vs 2.26 ms (80.26\% R@10, $n_p{=}160$ 2.08 ms at 80.71\%, 5.45 s build+save) and 4-bit ($n_p{=}160$) 3.06 vs 4.89 ms (96.31\% R@10, $n_p{=}82$ 2.70 ms at 95.20\%, 6.24 s build+save, vs 4.72 s unindexed sqlite-vec bit brute force at 56.9\% R@10). Single-document durable encrypted WAL \texttt{commit()} on the 268 MiB Quora 522.9K vault: Tier-2 0.68 to 0.74 ms median (\texttt{fsync=True}, 0.58 to 0.67 ms \texttt{fsync=False}, 0.75 KiB appended, 0/20 leaks) and Tier-2+3 passphrase 0.72 to 0.80 ms (\texttt{fsync=True}, 0.58 to 0.68 ms \texttt{fsync=False}, 0.78 KiB appended, 0/20 leaks) vs 0.26 ms unencrypted sqlite-vec bit+FTS5 (\texttt{FULL}, 0.19 ms \texttt{NORMAL}), 1.20 to 1.42 ms DuckDB \texttt{INSERT} (20K rows, unencrypted), 4.86 to 4.97 ms LanceDB \texttt{add()} (20K rows, unencrypted) and 379 to 385 ms synchronous v1.2.0 compaction (down from 611 to 682 ms in v1.1.0). Simeron v1.2.0 operational lifecycle on Quora 522.9K (isolated CPU-only processes): cold-start ready time (open + query 1) 362 ms 1-bit (273 MiB index RAM delta, 912 MiB process HWM including ~600 MiB PyTorch import), 493 ms 4-bit (466 MiB delta, 1,279 MiB HWM; 363 ms reloading 40 WAL frames) and 732 ms passphrase (466 MiB delta, 1,283 MiB HWM) vs Zvec FP32/INT4/INT8 30/37/37 ms (2,161/410/681 MiB delta), LanceDB Hybrid 61 ms (877 MiB delta), sqlite-vec bit+FTS5 104 ms (2.7 MiB delta, 92.8 ms/q steady), Qdrant Edge 1,231 ms (4,245 MiB delta) and DuckDB Hybrid 2,719 ms (5,063 MiB delta); FiQA 57.6K cold open + query 1: 310/540/486 ms Simeron 1b/4b/T3 (131/153/158 MiB delta) vs 21 to 22 ms Zvec (87 to 282 MiB), 22 ms sqlite-vec (2.9 MiB), 63 ms LanceDB (224 MiB), 247 ms Qdrant Edge (585 MiB) and 504 ms DuckDB (1,157 MiB). Non-blocking \texttt{compact\_background()} on 268 MiB Quora: 0.64 ms submit (Tier-2, 193 live searches at 2.20 ms med / 3.15 ms p95) and 0.58 ms submit (Passphrase, 178 live searches at 2.24 ms med / 3.22 ms p95, 0/20 leaks). Tight 1.00\% metadata pre-filtering on Quora 522.9K (5,229 matching docs, all engines 100.0\% purity and 10.0/10 returned, exact FP32 oracle 98.53 NDCG@10): Simeron 4-bit Hybrid \textbf{4.03 ms} (\textbf{98.54} NDCG@10), Simeron 1-bit 8.19 ms (98.50), LanceDB Hybrid 14.32 ms (97.12), sqlite-vec bit+FTS5 17.85 ms (97.74, $n{=}40$), DuckDB Hybrid 106.2 ms (99.34, $n{=}40$), and dense-only unencrypted Zvec INT8 1.34 ms (98.53), Qdrant Edge 1.68 ms (98.53), LanceDB Dense 6.33 ms (97.92) and DuckDB VSS 62.85 ms (98.53). Per-corpus 4-BEIR Simeron v1.1.0 4-bit vs Exact FP32 Oracle and Zvec INT8: SciFact 71.91 vs 69.90 and 70.03, FiQA 46.26 vs 46.76 and 46.75, TREC-COVID 88.37 vs 87.96 and 88.09, Quora 83.78 vs 83.43 and 83.33 (mean 72.58 vs 72.01 and 72.05; Simeron 1-bit 70.96, 45.36, 86.92 and 83.72, mean 71.74). Security tier parity (3-BEIR SciFact/FiQA/TREC-COVID): Tier-2 default 68.85 mean (1.58/2.42/4.34 ms, 6.52/50.30/171.32 MiB, 0 leaks), Tier-3 passphrase full AES-256-GCM envelope 68.85 mean (1.76/2.19/4.36 ms, 6.52/50.32/171.33 MiB, 0 leaks), zero-postings Bloom mode 68.54 mean (1.93/1.91/2.04 ms, 5.69/49.81/166.27 MiB, 0 leaks). 1M NIAH overall Hit@1 / Hit@5: Simeron 4-bit and 1-bit 65\% / 65\% (100\% Exact-ID, 30\% Semantic, 2.21 and 3.11 ms, 5.49 and 3.62 MiB, 0.32 and 0.37 s build), sqlite-vec f32+FTS5 15\% / 20\%, LanceDB Hybrid 10\% / 90\%, Zvec, Qdrant, FAISS and USearch 10\% / 10\%, DuckDB Hybrid 5\% / 5\%. LoCoMo (1,535 std cats 1 to 4 from v1.0.0; v1.1.0 all-cats 1 to 5 reaches 46.96 NDCG at 1.49 ms in 1.02 s total build vs 46.48 in 1.98 s): sqlite-vec f32+FTS5 49.54 (42.58 MiB, 3.16 ms, 20 leaks), Memvid v2 27.06 (54.32 MiB, 0.95 ms, 20 leaks, timed out past 180 s on SciFact). SciFact LEANN: 70.04 NDCG@10 in 22.63 MiB with 20/20 plaintext leaks (31.1 s/query on GPU, CPU timed out past 120 s).} \\
    \bottomrule
  \end{tabular}
  \begin{tablenotes}[flushleft]
    \fontsize{6.8}{7.8}\selectfont
    \item $^\dagger$LanceDB stores unencrypted binary Lance column files (0 raw ASCII substring hits out of 20 probes, not cryptographically encrypted). $^\ddagger$Quora columns measure the full encrypted hybrid vault; Cohere-1M columns measure vector-only IVF build+save and search. Cohere-1M build times include disk serialization for every engine.
  \end{tablenotes}
  \end{threeparttable}
\end{table}

\end{document}